\pdfoutput=1
\documentclass[11pt]{article}
\PassOptionsToPackage{hyperfootnotes=false}{hyperref}
\PassOptionsToPackage{table}{xcolor}
\usepackage[preprint]{acl}
\hypersetup{pdftitle={LoopDive: Cross-Depth Coupling for Speculative Decoding in Looped Transformers}, pdfauthor={Muhan Xiao, Shijian Li}}
\usepackage{times}
\usepackage{latexsym}
\usepackage[T1]{fontenc}
\usepackage[utf8]{inputenc}
\usepackage{microtype}
\usepackage{inconsolata}
\usepackage{graphicx}
\usepackage{amsmath}
\usepackage{amssymb}
\usepackage{amsthm}
\usepackage{booktabs}
\usepackage{multirow}
\usepackage[table]{xcolor}
\usepackage{algorithm}
\usepackage{algorithmic}

\definecolor{ldtint}{HTML}{EEF7F3}

\theoremstyle{definition}
\newtheorem{theorem}{Theorem}

\newcommand{\TV}{\operatorname{TV}}
\newcommand{\pos}[1]{\left[#1\right]_{+}}

\newcommand{\diagProbes}{192}
\newcommand{\gmGainLMGreedy}{18.6}
\newcommand{\gmGainLMStoch}{16.7}
\newcommand{\nSeedWins}{12}
\newcommand{\nTaskTests}{52}
\newcommand{\nTaskWins}{46}
\newcommand{\rlLMGainGreedy}{39.5}
\newcommand{\rlLMGainStoch}{29.4}
\newcommand{\rlLMTpsGain}{38.7}
\newcommand{\rlFullFusedReuse}{81.1}
\newcommand{\rlLMFreqRatio}{2.8}
\newcommand{\rlDirectFusedSeven}{74.1}

\title{LoopDive: Cross-Depth Coupling for\\Speculative Decoding in Looped Transformers}

\author{Muhan Xiao$^{1}$ \and Shijian Li$^{2}$\thanks{Corresponding author.}\\
\normalfont $^{1}$College of Artificial Intelligence, Zhejiang University\\
\normalfont $^{2}$College of Computer Science and Technology, Zhejiang University\\
\texttt{\{humor,shijianli\}@zju.edu.cn}}

\begin{document}
\maketitle

\begin{abstract}
Looped language models reuse the same layers across depth, allowing a speculative decoder to verify one block while drafting the next. Starting early requires anticipating how many proposals the verifier will accept and which token it will emit next. Guessing this boundary incorrectly wastes the draft, while waiting leaves less time to prepare it. We introduce LoopDive, a speculative decoder built on the observation that a boundary can be hard to predict yet easy to preserve. Many boundaries may be plausible even when their probabilities barely change with depth. LoopDive previews the boundary midway through a verification stage and drafts in the remaining calls. During sampling, it keeps the sampled boundary whenever its probability exceeds a retained uniform height, maximizing uninterrupted agreement across consecutive checks while preserving exact autoregressive sampling. With identical drafter weights and runtime on Huginn, geometric mean speedup over autoregressive sampling rises from 7.32$\times$ for LoopMax to 8.80$\times$ for LoopDive.
\end{abstract}

\section{Introduction}
\label{sec:intro}

Looped language models gain depth by applying the same Transformer layers repeatedly \citep{geiping,ouro,retro}. Each pass costs time even though it adds no parameters. On Recurrent-Llama (R-Llama), our autoregressive decoder calls the recurrent core 32 times per token. Weight sharing also creates an opportunity. The same call can run the first pass over one token and the last pass over another \citep{wavefront,loopspec}. When reading weights dominates the cost, adding tokens to a call is much cheaper than making another call.

Speculative decoding supplies extra tokens by asking a cheaper model to draft a block that the target verifies in parallel \citep{leviathan,chen}. Keeping several blocks in flight requires a new draft whenever the oldest block finishes. The decoder can prepare candidate continuations during verification \citep{ssd,tidar,fusespec}. Waiting for a deeper check improves the prediction but leaves less time to draft. On Recurrent-Llama we stagger four blocks, finishing one per eight-call stage in steady state. Our drafter needs four calls, so it must start by the midpoint. Can a draft started at depth four survive to depth 32?

\begin{figure}[t]
\centering
\includegraphics[width=\columnwidth]{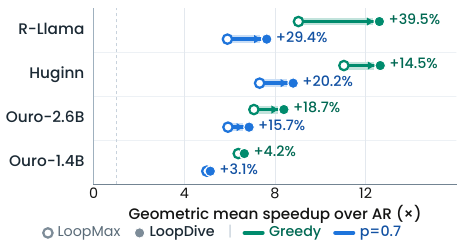}
\caption{Matched-drafter geometric mean speedup over AR across four looped models on the 2,048-token suite (Table~\ref{tab:main_4model}). Open circles show LoopMax and filled circles show LoopDive.}
\label{fig:hero}
\end{figure}

\begin{figure*}[t]
\centering
\includegraphics[width=\textwidth]{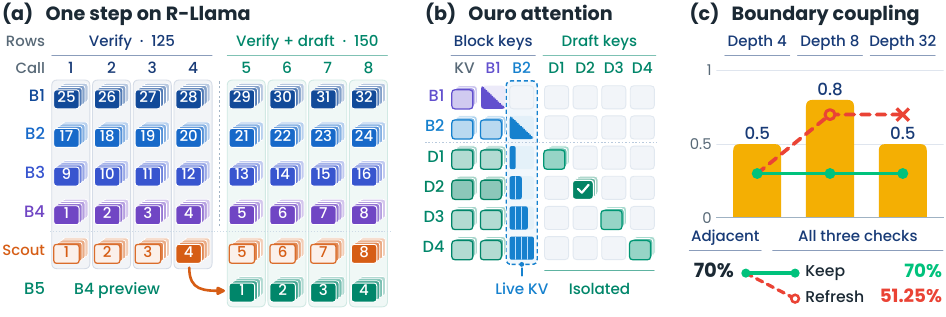}
\caption{(a) Stacks show the pass index for 25 rows. The scout previews B4 to start B5 while B1 finishes. (b) On Ouro, triangles denote causal attention. Drafts share cached context and read different prefixes of B2. D2 is selected here. (c) Bars show one boundary's probability and lines trace sample heights. Agreement includes both outcomes in this example.}
\label{fig:overview}
\end{figure*}

Suppose the newest block proposes a newline after \texttt{return total}. An early check rejects it and predicts \texttt{+}, so the drafter starts work on \texttt{tax}. The next check also rejects the newline but emits \texttt{/}, suggesting \texttt{count}. Both checks agree on where to stop, yet the draft after \texttt{+} is unusable. The accepted length and the token that follows it together determine the next prefix. We call this pair the boundary. Even if the final check returns to \texttt{+}, the work on \texttt{tax} is already lost.

During sampling, a boundary can be hard to predict and easy to preserve. Consider two checks that are uniform over the same ten boundaries. Even with perfect knowledge of this distribution, a single fixed guess matches one draw in ten. Two independent draws agree just as rarely. Drawing once and retaining the sample guarantees agreement without changing either distribution. As probabilities change with depth, the mass common to all checks limits how often the draft can survive.

LoopDive previews the newest block halfway through a verification stage (Figure~\ref{fig:overview}a), drafting B5 in the calls that finish B1. On Recurrent-Llama, one coupled draw matches nearly the coverage of four ranked guesses, so we prepare one continuation and recheck at stage end. On Ouro, a ranked list wins, so we draft four continuations in parallel. Greedy decoding compares boundaries directly. During sampling, we draw a boundary and a uniform height below its probability, keeping both whenever the new probability exceeds that height and redrawing on a miss in proportion to probability gain. Only the full-depth verifier releases tokens.

We make three contributions.
\begin{itemize}
\item We separate boundary prediction from draw preservation, using list coverage versus distribution overlap to choose between branching and single-draft coupling.
\item We introduce LoopDive to draft during verification and couple full boundaries across depths. For fixed check laws, height retention maximizes uninterrupted agreement on every consecutive interval, and we prove exact autoregressive sampling.
\item LoopDive beats matched LoopMax on all four looped models, lifting cross-model geometric mean speedup by \gmGainLMGreedy\% greedy and \gmGainLMStoch\% sampling (Figure~\ref{fig:hero}).
\end{itemize}

\section{Related Work}
\label{sec:related}

\paragraph{Speculative Decoding.}
Speculative decoding pairs a fast drafter with parallel target verification \citep{leviathan,chen}. Auxiliary heads, feature prediction, and block diffusion cut drafting cost \citep{medusa,eagle,dflash}. When drafting overlaps verification, the next prefix is still uncertain. SSD prepares continuations for likely length--token pairs \citep{ssd}. PaPaSpec allocates parallel budget by confidence \citep{papaspec}, JetSpec++ and HeadStart score boundary outcomes via foresight or partial target features \citep{jetspecpp,headstart}, and DPara defers next-token conditioning until verification ends \citep{dpara}. TiDAR and FuseSpec draft and verify in one pass \citep{tidar,fusespec}. In a looped model, the verifier revisits the same block across depth, repeatedly confirming or invalidating a draft in progress.

\paragraph{Looped LM Speculative Decoding.}
WaveFront and LoopSpec use shared weights to advance tokens at different depths in one call \citep{wavefront,loopspec}. Proposals come from suffix retrieval, recursive tree expansion, or diffusion drafting \citep{loopfill,loopahead,loopd}. LoopSkim checks drafts across depths with per-position shared randomness \citep{loopskim}, while other work studies long contexts, sparse experts, and mixed-depth serving \citep{loopcache,loopseer,mixloop}. Floodgates drafts from mask tokens with optional refinement, and CPD reuses per-position noise across refinements \citep{floodgates,cpd}. LoopMax extends a tentative window across shallow checks before full verification \citep{loopmax}, and 2DSD drafts from early readouts before a deeper gate promotes or forks continuations for tokenwise verification \citep{two}. LoopDive drafts halfway through a stage alongside verification and couples the full boundary across depths to preserve drafts through intervening checks.

\paragraph{Coupled Speculative Sampling.}
A coupling coordinates random draws while preserving marginals. Shared Gumbel noise couples token choices \citep{coupling}, and \citet{scd} compare it with maximal coupling across visual Jacobi iterations. Among valid single-draft verifiers, Block Verification maximizes expected output length for fixed iterations \citep{blockverify}. We fix the verification rule and ask how often a successor prefix survives every intervening check. For two distributions, maximal coupling attains their overlap \citep{maximal,jacob}. For several distributions, common mass bounds agreement \citep{doeblin}. \citet[Ch.~3, Theorem~9.3]{thorisson} implies one coupling attains this bound for all intervals ending at a given check. For a fixed draft and check laws, LoopDive attains it simultaneously on every consecutive interval online.

\section{Method}
\label{sec:method}

LoopDive chooses a prefix for the next draft, decides whether to keep it as verification proceeds, and fits the draft into the remaining calls. We address these decisions in turn.

\subsection{Where the Next Block Starts}
\label{sec:boundary}

Let $x$ be a prefix, possibly tentative, and $y_{1:W}$ a block of proposed tokens. We call the last token of $x$ the anchor. Each verification check accepts $j$ proposals and emits a correction $z$ at the first rejection, or a bonus token if it accepts all $W$. The boundary $e$ and the prefix for the next draft are
\begin{equation}
\label{eq:prefix}
e=(j,z), \qquad x'=x\,y_{1:j}\,z .
\end{equation}
For a fixed block, two checks produce the same successor prefix exactly when they agree on $e$, with $z$ becoming the anchor for the successor.

Each greedy check accepts proposals up to the first mismatch with its argmax, breaking ties deterministically. For sampling, fix the realized draft and index successive checks by $t$. Let $q_i$ be the actual proposal law for $y_i$ given the ancestors and $y_{<i}$, and write $p_{t,i}$ for the readout after $x\,y_{<i}$ at check $t$. Both include temperature scaling and truncation. Modified rejection \citep{leviathan,chen} accepts slot $i$ with probability $\alpha_{t,i}=\min\{1,p_{t,i}(y_i)/q_i(y_i)\}$.

The first $j$ proposals must survive and slot $j+1$ must stop and emit $z$. Thus
\begin{equation}
\label{eq:law}
F_t(j,z)=\biggl(\prod_{i=1}^{j}\alpha_{t,i}\biggr)
(1-\alpha_{t,j+1})\,r_{t,j+1}(z),
\end{equation}
where $r_{t,i}$ normalizes $\pos{p_{t,i}-q_i}$. When the residual vanishes, the slot never rejects and its emission law is immaterial. At the bonus slot $i=W+1$ we set $\alpha_{t,i}=0$ and $r_{t,i}=p_{t,i}$, with an empty product equal to one.

\subsection{Preserving a Draft Across Checks}
\label{sec:couple}

Return to the operator after \texttt{total}. A later readout may be less likely to stop there yet more likely to emit \texttt{+} when it does, leaving $F_t(j,\texttt{+})$ unchanged. Requiring each token emission to follow its own conditional law given the pair of lengths can discard this common mass even under optimal length coupling (Appendix~\ref{app:separation}). We couple the whole boundary.

Represent each event $e$ by a column of unit width and height $F_t(e)$ so that the region under all columns has unit area:
\begin{equation*}
\mathcal D_t=\{(e,h): 0\le h < F_t(e)\}.
\end{equation*}
At the first check, draw $E_1\sim F_1$ and a uniform height $H_1$ in $[0,F_1(E_1))$, making $X_1=(E_1,H_1)$ uniform on $\mathcal D_1$. Each later check keeps the point if its column still covers it, and otherwise draws uniformly from the newly added area:
\begin{equation}
\label{eq:update}
X_{t+1}=
\begin{cases}
X_t, & H_t<F_{t+1}(E_t),\\
U_t, & \text{otherwise},
\end{cases}
\end{equation}
where $U_t$ is an independent uniform draw on $\mathcal D_{t+1}\setminus\mathcal D_t$. On a hit, testing $H_t<F_{t+1}(E_t)$ requires only the truncated target probabilities along the block and the single conditional emission row for $E_t$, avoiding full $(W{+}1){\times}|\mathcal V|$ residual tables unless a miss occurs. Applying this two-distribution construction \citep[Ch.~1, Sec.~4.5]{thorisson} sequentially gives each adjacent pair the law of \citet[Algorithm~2]{jacob}, while we carry the height across checks.

\begin{theorem}[Uninterrupted agreement]
\label{thm:retain}
Fix the draft and check distributions independently of the verification draws. Equation~\eqref{eq:update} gives $E_t\sim F_t$ at each check and, among couplings with these marginals, simultaneously maximizes uninterrupted agreement on every consecutive interval $[a,b]$:
\begin{equation}
\label{eq:keep}
\Pr(E_a=\cdots=E_b)=\sum_e \min_{a\le t\le b} F_t(e).
\end{equation}
\end{theorem}

For any event $e$, no coupling can assign more probability to uninterrupted agreement than its shortest column height, and every point below that height survives every check. Equal lost and gained areas preserve uniformity, extending optimality to any fixed nonnegative weighted sum of survival probabilities, as shown in Appendix~\ref{app:proof}.

Figure~\ref{fig:overview}c shows why the sampler keeps the height. When a boundary gains probability at the middle check, a fresh height can fall in the newly added area. If the probability returns to its original value, that fresh height forces a redraw, whereas the original height survives. Both rules match adjacent checks equally often, yet uninterrupted three-check survival is 70\% with retention versus 51.25\% with refresh. Appendix~\ref{app:proof} derives the corresponding change in expected cost, which is nonpositive when double misses are subadditive and zero when miss costs add.

\subsection{Drafting During Verification}
\label{sec:tick}

Let $R$ be the recurrent calls required to verify a block. LoopDive splits them into $G$ stages of two halves of $d=R/(2G)$ calls and keeps one block in each stage. Each steady-state step advances every block by one stage, finishes the oldest, and previews the newest to draft its successor. For a drafter needing $r$ calls and a concurrent row budget $C$,
\begin{equation}
\label{eq:budget}
r\le d=\frac{R}{2G},\qquad (G+B+S)(W+1)\le C .
\end{equation}
Each of the $G$ verification blocks, $B$ candidate drafts, and $S$ auxiliary blocks occupies an anchor plus $W$ token rows.

Figure~\ref{fig:overview}a follows four blocks advancing through a 32-loop model eight passes apart. A scout runs a separate copy of the newest block B4 using provisional last-loop prefix states. After four calls, its boundary preview starts a draft for B5. Calls five through eight advance the draft alongside the scout and all four verification blocks, whereas Huginn runs its two recurrent draft passes in calls five and six. At step end, B1 releases its output. If generation continues and B1 confirms its boundary, the scout rechecks B4 at depth eight, replacing B5 alone on a change, and B4 reaches depth 32 three steps later once B2 and B3 also confirm.

Figure~\ref{fig:overview}b shows how four-loop Ouro prepares candidate continuations in parallel across two-call steps. A readout after the first call shortlists four candidate boundaries for the newer block. The second call computes all four candidate continuations alongside finishing the oldest block. Ranking only allocates work. When the older block confirms its boundary, the newer block draws its first coupled check at depth two, projects only the matching branch through the output head, and couples that draw to depth four. A miss drafts separately from the sampled prefix.

Drafter and verifier use separate attention projections and share recurrent feed-forward weights. Attention masks keep verification causal while each draft reads committed context, its own proposed prefix, and attends bidirectionally within its block while masking sibling branches. A change at the oldest block's final check discards younger blocks and runs folded refill (Appendix~\ref{app:execution}, Algorithm~\ref{alg:tick}).

\begin{figure*}[t]
\centering
\includegraphics[width=\textwidth]{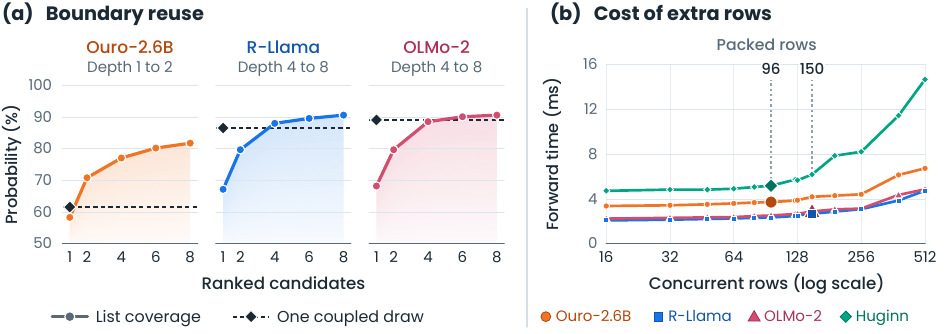}
\caption{(a) On R-Llama and OLMo-2, one coupled draw approaches the coverage of four ranked boundaries (192 causal blocks per model, $p{=}0.7$). Dashed lines mark expected $1{-}\TV$ agreement. (b) Causal forward time at context $P{=}1{,}024$ for one Ouro loop or prelude plus four deep-model loops. Large markers show peak widths.}
\label{fig:cost}
\end{figure*}

\begin{theorem}[Exact sampling]
\label{thm:exact}
Assign mutually independent proposal and verification draws to all potential blocks. Ancestors determine which blocks reach release without observing descendants' draws, and ancestor history plus realized draft fix the check sequence and its distributions. With actual conditional proposal laws and final readouts matching the causal target, released tokens follow the autoregressive law in exact arithmetic.
\end{theorem}

Conditional on the draft, Theorem~\ref{thm:retain} gives the final boundary the same law as sequential modified rejection, where averaging over each proposal recovers the target token law. A conservative cache guard checks only the committed prefix so previews never trigger switching (Appendix~\ref{app:capacity}).

\subsection{When One Draft Suffices}
\label{sec:when}

For a fixed block, let $A_B$ be the set of the $B$ most likely boundaries under $F_t$. A ranked list misses when the next boundary falls outside $A_B$, while a single coupled draft misses when the sampled boundary changes. By Theorem~\ref{thm:retain}, one coupled draw supplies a usable prefix at least as often as the list at the next check if and only if
\begin{equation}
\label{eq:one_draft}
\TV(F_t,F_{t+1}) \le F_{t+1}(A_B^{c}).
\end{equation}
The total variation distance on the left measures probability shift between checks, while the right side measures mass left uncovered by the list. Figure~\ref{fig:cost}a compares the corresponding success rates on fixed drafts. On R-Llama and OLMo-2, the expected agreement of one coupled draw approaches the observed coverage of four ranked guesses, whereas the single top guess falls well short. On Ouro-2.6B, the ranked list retains a clear advantage.

Each extra draft adds rows to the same forward call. When weight reads dominate, those rows amortize the cost of loading recurrent weights alongside verification \citep{roofline}. Near the packed widths we use, forward time grows much more slowly than the row count, as Figure~\ref{fig:cost}b shows. On Ouro, we use this capacity to prepare four continuations in parallel. On deeper models, a scout refines the parent's boundary while one fused draft extends the tentative prefix. Table~\ref{tab:app_schedules} lists the packed widths for each model.

\begin{table*}[!t]
\centering
\footnotesize
\renewcommand{\arraystretch}{0.88}
\setlength{\tabcolsep}{5.648pt}
\begin{tabular}{llrrrrrrrrrr}
\toprule
 & & \multicolumn{7}{c}{Speedup over AR by task ($\times$)} & \multicolumn{3}{c}{Summary} \\
\cmidrule(lr){3-9} \cmidrule(l){10-12}
Model & Method & GSM & MATH & AIME & HE & MBPP & BBH & MT & Geo. ($\times$) & $\tau$ & Tok/s \\
\midrule
\multicolumn{12}{c}{\textit{Greedy decoding ($T{=}0$)}} \\
\midrule
\multirow{5}{*}{Ouro-2.6B} & AR & 1.00 & 1.00 & 1.00 & 1.00 & 1.00 & 1.00 & 1.00 & 1.00 & 1.00 & 83.0 \\
 & LoopSpec & 3.04 & 2.88 & 2.97 & 3.22 & 3.02 & 2.86 & 2.67 & 2.95 & 3.63 & 240.0 \\
 & Floodgates & 3.64 & 4.50 & 3.66 & 4.45 & 2.83 & 3.85 & 1.97 & 3.44 & 5.18 & 265.0 \\
 & LoopMax & 7.19 & 7.69 & 7.50 & 11.06 & 5.59 & 7.60 & 4.53 & 7.07 & 8.59 & 548.6 \\
 & \cellcolor{ldtint}\textbf{LoopDive} & \cellcolor{ldtint}\textbf{9.14} & \cellcolor{ldtint}\textbf{8.55} & \cellcolor{ldtint}\textbf{9.29} & \cellcolor{ldtint}\textbf{12.29} & \cellcolor{ldtint}\textbf{6.74} & \cellcolor{ldtint}\textbf{9.22} & \cellcolor{ldtint}\textbf{5.29} & \cellcolor{ldtint}\textbf{8.39} & \cellcolor{ldtint}\textbf{11.92} & \cellcolor{ldtint}\textbf{637.3} \\
\midrule
\multirow{5}{*}{Ouro-1.4B} & AR & 1.00 & 1.00 & 1.00 & 1.00 & 1.00 & 1.00 & 1.00 & 1.00 & 1.00 & 163.8 \\
 & LoopSpec & 2.88 & 2.72 & 2.81 & 3.12 & 2.82 & 2.70 & 2.38 & 2.77 & 3.49 & 435.0 \\
 & Floodgates & 3.41 & 3.84 & 2.84 & 3.77 & 2.60 & 3.32 & 1.80 & 3.00 & 4.55 & 432.7 \\
 & LoopMax & 6.72 & 6.60 & 6.87 & 9.73 & 5.16 & 7.17 & \textbf{3.90} & 6.38 & 7.87 & \textbf{914.5} \\
 & \cellcolor{ldtint}\textbf{LoopDive} & \cellcolor{ldtint}\textbf{7.76} & \cellcolor{ldtint}\textbf{6.88} & \cellcolor{ldtint}\textbf{7.19} & \cellcolor{ldtint}\textbf{10.31} & \cellcolor{ldtint}\textbf{5.35} & \cellcolor{ldtint}\textbf{7.54} & \cellcolor{ldtint}3.59 & \cellcolor{ldtint}\textbf{6.65} & \cellcolor{ldtint}\textbf{10.10} & \cellcolor{ldtint}909.0 \\
\midrule
\multirow{6}{*}{\shortstack[l]{Recurrent-\\Llama-3.2}} & AR & 1.00 & 1.00 & -- & 1.00 & 1.00 & 1.00 & -- & 1.00 & 1.00 & 77.6 \\
 & LoopSpec & 5.09 & 6.17 & -- & 6.46 & 6.01 & 5.84 & -- & 5.90 & 8.46 & 474.8 \\
 & Floodgates & 5.78 & 7.09 & -- & 7.27 & 6.27 & 7.02 & -- & 6.66 & 10.22 & 541.5 \\
 & CPD & 5.78 & 7.09 & -- & 7.27 & 6.27 & 7.02 & -- & 6.66 & 10.22 & 541.5 \\
 & LoopMax & 6.38 & 9.24 & -- & 13.24 & 7.53 & 10.24 & -- & 9.04 & 11.91 & 781.2 \\
 & \cellcolor{ldtint}\textbf{LoopDive} & \cellcolor{ldtint}\textbf{8.43} & \cellcolor{ldtint}\textbf{12.87} & \cellcolor{ldtint}-- & \cellcolor{ldtint}\textbf{18.24} & \cellcolor{ldtint}\textbf{11.92} & \cellcolor{ldtint}\textbf{13.51} & \cellcolor{ldtint}-- & \cellcolor{ldtint}\textbf{12.61} & \cellcolor{ldtint}\textbf{22.71} & \cellcolor{ldtint}\textbf{1083.9} \\
\midrule
\multirow{6}{*}{Huginn-3.5B} & AR & 1.00 & 1.00 & 1.00 & 1.00 & 1.00 & 1.00 & 1.00 & 1.00 & 1.00 & 29.5 \\
 & LoopSpec & 3.81 & 3.95 & 4.49 & 4.64 & 4.02 & 3.46 & 3.59 & 3.98 & 5.25 & 117.6 \\
 & Floodgates & 7.09 & 7.78 & 8.30 & 7.58 & 5.93 & 6.87 & 5.79 & 6.99 & 8.05 & 212.1 \\
 & CPD & 7.09 & 7.78 & 8.30 & 7.59 & 5.94 & 6.88 & 5.78 & 6.99 & 8.05 & 212.1 \\
 & LoopMax & 10.34 & 12.87 & \textbf{19.90} & \textbf{18.08} & 7.83 & 8.71 & 6.13 & 11.04 & 12.36 & 327.0 \\
 & \cellcolor{ldtint}\textbf{LoopDive} & \cellcolor{ldtint}\textbf{12.74} & \cellcolor{ldtint}\textbf{14.53} & \cellcolor{ldtint}18.87 & \cellcolor{ldtint}16.78 & \cellcolor{ldtint}\textbf{9.02} & \cellcolor{ldtint}\textbf{11.64} & \cellcolor{ldtint}\textbf{8.41} & \cellcolor{ldtint}\textbf{12.65} & \cellcolor{ldtint}\textbf{17.71} & \cellcolor{ldtint}\textbf{384.2} \\
\midrule
\multicolumn{12}{c}{\textit{Sampling ($T{=}1$, $p{=}0.7$)}} \\
\midrule
\multirow{5}{*}{Ouro-2.6B} & AR & 1.00 & 1.00 & 1.00 & 1.00 & 1.00 & 1.00 & 1.00 & 1.00 & 1.00 & 82.2 \\
 & LoopSpec & 2.68 & 2.60 & 2.63 & 2.83 & 2.66 & 2.49 & 2.30 & 2.60$\pm$0.01 & 3.55 & 209.3 \\
 & Floodgates & 3.20 & 3.94 & 3.17 & 3.81 & 2.76 & 3.56 & 1.65 & 3.05$\pm$0.02 & 4.72 & 227.8 \\
 & LoopMax & 6.08 & 6.66 & 6.33 & 8.11 & 4.88 & 7.00 & 3.61 & 5.92$\pm$0.15 & 7.51 & 449.4 \\
 & \cellcolor{ldtint}\textbf{LoopDive} & \cellcolor{ldtint}\textbf{7.43} & \cellcolor{ldtint}\textbf{7.41} & \cellcolor{ldtint}\textbf{7.52} & \cellcolor{ldtint}\textbf{9.45} & \cellcolor{ldtint}\textbf{6.18} & \cellcolor{ldtint}\textbf{7.90} & \cellcolor{ldtint}\textbf{3.74} & \cellcolor{ldtint}\textbf{6.86$\pm$0.19} & \cellcolor{ldtint}\textbf{10.41} & \cellcolor{ldtint}\textbf{502.3} \\
\midrule
\multirow{5}{*}{Ouro-1.4B} & AR & 1.00 & 1.00 & 1.00 & 1.00 & 1.00 & 1.00 & 1.00 & 1.00 & 1.00 & 160.9 \\
 & LoopSpec & 2.30 & 2.21 & 2.30 & 2.50 & 2.27 & 2.12 & 1.73 & 2.19$\pm$0.01 & 3.34 & 332.9 \\
 & Floodgates & 2.88 & 3.21 & 2.43 & 3.39 & 2.12 & 2.99 & 1.46 & 2.55$\pm$0.04 & 4.10 & 356.2 \\
 & LoopMax & 5.57 & \textbf{5.10} & 5.47 & 7.29 & 3.98 & 5.87 & \textbf{2.92} & 4.99$\pm$0.08 & 6.76 & \textbf{699.7} \\
 & \cellcolor{ldtint}\textbf{LoopDive} & \cellcolor{ldtint}\textbf{5.83} & \cellcolor{ldtint}4.95 & \cellcolor{ldtint}\textbf{5.86} & \cellcolor{ldtint}\textbf{8.11} & \cellcolor{ldtint}\textbf{4.45} & \cellcolor{ldtint}\textbf{5.97} & \cellcolor{ldtint}2.62 & \cellcolor{ldtint}\textbf{5.14$\pm$0.04} & \cellcolor{ldtint}\textbf{8.83} & \cellcolor{ldtint}668.0 \\
\midrule
\multirow{6}{*}{\shortstack[l]{Recurrent-\\Llama-3.2}} & AR & 1.00 & 1.00 & -- & 1.00 & 1.00 & 1.00 & -- & 1.00 & 1.00 & 76.7 \\
 & LoopSpec & 3.53 & 3.96 & -- & 4.29 & 4.09 & 4.00 & -- & 3.96$\pm$0.05 & 8.39 & 309.1 \\
 & Floodgates & 3.18 & 4.04 & -- & 4.86 & 4.41 & 5.24 & -- & 4.28$\pm$0.06 & 6.52 & 330.9 \\
 & CPD & 4.67 & 5.11 & -- & 5.33 & 5.21 & 5.39 & -- & 5.13$\pm$0.11 & 9.64 & 397.8 \\
 & LoopMax & 4.50 & 4.36 & -- & 7.55 & 6.98 & 6.96 & -- & 5.90$\pm$0.15 & 9.03 & 439.7 \\
 & \cellcolor{ldtint}\textbf{LoopDive} & \cellcolor{ldtint}\textbf{6.34} & \cellcolor{ldtint}\textbf{6.37} & \cellcolor{ldtint}-- & \cellcolor{ldtint}\textbf{8.74} & \cellcolor{ldtint}\textbf{8.19} & \cellcolor{ldtint}\textbf{9.02} & \cellcolor{ldtint}-- & \cellcolor{ldtint}\textbf{7.63$\pm$0.23} & \cellcolor{ldtint}\textbf{20.13} & \cellcolor{ldtint}\textbf{574.3} \\
\midrule
\multirow{6}{*}{Huginn-3.5B} & AR & 1.00 & 1.00 & 1.00 & 1.00 & 1.00 & 1.00 & 1.00 & 1.00 & 1.00 & 29.3 \\
 & LoopSpec & 3.07 & 3.25 & 3.60 & 4.07 & 3.48 & 3.12 & 3.14 & 3.37$\pm$0.04 & 4.88 & 98.7 \\
 & Floodgates & 3.65 & 4.88 & 4.69 & 5.41 & 3.36 & 4.79 & 2.78 & 4.11$\pm$0.17 & 4.67 & 121.9 \\
 & CPD & 5.04 & 6.09 & 6.22 & 6.19 & 5.26 & 6.01 & 4.69 & 5.61$\pm$0.05 & 7.14 & 165.9 \\
 & LoopMax & 6.09 & 8.64 & 8.65 & \textbf{11.99} & 5.85 & 7.46 & 4.79 & 7.32$\pm$0.13 & 8.40 & 213.7 \\
 & \cellcolor{ldtint}\textbf{LoopDive} & \cellcolor{ldtint}\textbf{8.05} & \cellcolor{ldtint}\textbf{9.70} & \cellcolor{ldtint}\textbf{10.78} & \cellcolor{ldtint}11.96 & \cellcolor{ldtint}\textbf{7.85} & \cellcolor{ldtint}\textbf{9.15} & \cellcolor{ldtint}\textbf{5.77} & \cellcolor{ldtint}\textbf{8.80$\pm$0.38} & \cellcolor{ldtint}\textbf{13.36} & \cellcolor{ldtint}\textbf{256.2} \\
\bottomrule
\end{tabular}
\caption{Task geometric means of speedup (Geo.) and $\tau$ (pre-truncation tokens per equivalent target pass), pooled Tok/s, and three-seed sampling means with SD on Geo. LoopMax and LoopDive share drafters on all four models. Bold marks group maxima.}
\label{tab:main_4model}
\end{table*}

\section{Experiments}
\label{sec:experiments}

\subsection{Experimental Setup}
\label{sec:setup}

We evaluate Ouro-1.4B and Ouro-2.6B with four recurrent passes \citep{ouro} alongside Recurrent-Llama-3.2 and Huginn-3.5B with 32 passes \citep{retro,geiping}, and include recurrent OLMo-2 \citep{olmo2,retro} in our ablation and output-cap studies. Baselines are autoregressive decoding, LoopSpec \citep{loopspec}, Floodgates \citep{floodgates}, and LoopMax \citep{loopmax}, plus CPD \citep{cpd} on Floodgates for R-Llama and Huginn. LoopDive and LoopMax share identical drafter weights on every main model, using released LoopMax drafters on Ouro and Huginn and our tied four-pass drafter on R-Llama.

The main suite spans GSM8K \citep{gsm}, MATH500 \citep{math,subset}, and AIME 2025 \citep{aime} for math, HumanEval \citep{humaneval} and MBPP \citep{mbpp} for code, BBH \citep{bbh} for reasoning, and two-turn MT-Bench \citep{mtbench} for dialogue, omitting AIME and MT-Bench on R-Llama. Each turn allows up to 2,048 new tokens under greedy decoding and nucleus sampling at temperature 1 and threshold 0.7, with ablations also testing 0.9.

\begin{figure*}[!t]
\centering
\includegraphics[width=\textwidth]{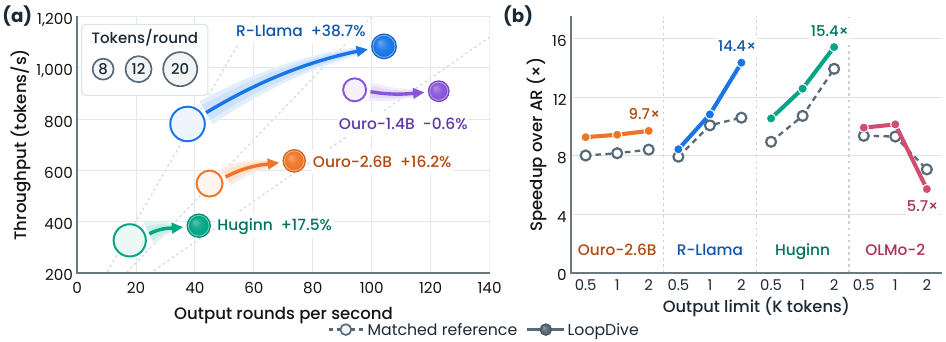}
\caption{(a) Pooled greedy throughput with matched drafters on the 2,048-token suite. Open circles show LoopMax and filled circles show LoopDive, with circle area proportional to tokens per round. Dashed rays mark constant tokens per round. (b) Greedy speedup over AR across output caps on the same 48 prompts per model (LoopMax on Ouro-2.6B, four-stage folded refill on deep models).}
\label{fig:gains}
\end{figure*}

For the main comparison, we decode one request at a time on an NVIDIA H200 in a shared BF16 runtime with CUDA Graphs and paged KV caches. Timing starts after the first output token and excludes host stop-check bookkeeping. We report equal-task geometric mean speedup over autoregressive decoding, pooled throughput as total tokens over total time, three-seed means for sampling, output rounds per second including refills, and efficiency $\tau$ as pre-truncation committed tokens per equivalent target pass. Appendix~\ref{app:setup} details all settings and runtime calibrations.

\subsection{Decoding Performance}
\label{sec:main}

LoopDive achieves the highest geometric mean speedup in both modes on all four models, leading \nTaskWins{} of \nTaskTests{} task comparisons and every sampling seed (Tables~\ref{tab:main_4model} and~\ref{tab:app_seeds}). Over matched LoopMax, it lifts cross-model geometric mean speedup by \gmGainLMGreedy\% greedy and \gmGainLMStoch\% sampling, up to \rlLMGainGreedy\% and \rlLMGainStoch\% on R-Llama.

Throughput equals tokens per output round multiplied by rounds per second (Figure~\ref{fig:gains}a). On every model, LoopDive releases fewer tokens per greedy round than LoopMax, yet completes rounds much more often. On R-Llama, staggering four blocks completes \rlLMFreqRatio$\times$ as many rounds per second as LoopMax including refills, lifting pooled greedy throughput by \rlLMTpsGain\% despite releasing half as many tokens per round.

On Ouro-1.4B, those effects nearly cancel. LoopDive leads under equal task weights, whereas LoopMax leads pooled throughput because MT-Bench takes roughly half of LoopDive's decode time. Table~\ref{tab:app_sensitivity} shows that excluding MT-Bench reverses the pooled ranking in both modes.

We vary the output cap on a fixed prompt set per model (Figure~\ref{fig:gains}b). At 2,048 tokens, LoopDive keeps its greedy lead over LoopMax on Ouro-2.6B and over folded refill on R-Llama and Huginn, whereas folded refill overtakes LoopDive on OLMo-2. Doubling the cap to that limit on OLMo-2 raises midpoint draft reuse from 82.3\% to 93.7\%, yet greedy output falls from 6.69 to 3.49 tokens per round (Table~\ref{tab:app_caps}). An early check can accurately predict both a first-slot rejection and its correction, preserving the next draft while advancing by only one token. Table~\ref{tab:app_autopsy} shows that OLMo-2 yield still drops at late positions on exact-KV AR prefixes.

In our FP32 tests, greedy outputs matched the autoregressive reference and sampled token frequencies were consistent with the target law on tested prefixes. BF16 accuracy on math and reasoning tasks was generally close to the reference, with the largest drop on GSM8K under nucleus sampling with Huginn (Appendix~\ref{app:checks}).

\begin{table*}[t]
\centering
\footnotesize
\renewcommand{\arraystretch}{0.92}
\setlength{\tabcolsep}{2.95pt}
\begin{tabular}{@{}llrrrrrrrrr@{}}
\toprule
\multicolumn{2}{@{}l}{Deep models ($R{=}32$)} & \multicolumn{3}{c}{R-Llama ($\times$)} & \multicolumn{3}{c}{Huginn-3.5B ($\times$)} & \multicolumn{3}{c}{OLMo-2 ($\times$)} \\
\cmidrule(lr){3-5} \cmidrule(lr){6-8} \cmidrule(l){9-11}
\multicolumn{2}{@{}l}{Schedule} & Greedy & $p{=}0.7$ & $p{=}0.9$ & Greedy & $p{=}0.7$ & $p{=}0.9$ & Greedy & $p{=}0.7$ & $p{=}0.9$ \\
\midrule
\multicolumn{2}{@{}l}{Single stage} & 5.45 & 3.76$\pm$0.12 & 2.82$\pm$0.11 & 7.59 & 5.95$\pm$0.05 & 4.63$\pm$0.07 & 5.72 & 4.11$\pm$0.22 & 3.03$\pm$0.05 \\
\multicolumn{2}{@{}l}{LoopMax} & 6.24 & 3.96$\pm$0.22 & 2.83$\pm$0.10 & 8.91 & 6.11$\pm$0.12 & 4.90$\pm$0.16 & -- & -- & -- \\
\addlinespace[1.5pt]
4 stages\hspace{3.5pt} & Folded refill & 8.26 & 5.04$\pm$0.28 & 3.70$\pm$0.06 & 8.90 & 6.62$\pm$0.06 & 5.31$\pm$0.24 & 9.23 & 5.69$\pm$0.24 & 4.04$\pm$0.15 \\
 & Post-scout & 8.79 & 5.21$\pm$0.19 & \textbf{3.90}$\pm$0.18 & \textbf{10.91} & \textbf{8.17}$\pm$0.22 & \textbf{6.85}$\pm$0.18 & 9.54 & 5.78$\pm$0.21 & \textbf{4.39}$\pm$0.11 \\
 & Midpoint only & 8.87 & \textbf{5.28}$\pm$0.09 & 3.73$\pm$0.11 & 9.68 & 7.06$\pm$0.14 & 5.86$\pm$0.26 & 9.93 & \textbf{6.08}$\pm$0.25 & 4.31$\pm$0.07 \\
\rowcolor{ldtint}  & \textbf{LoopDive} & \textbf{9.35} & 5.06$\pm$0.05 & 3.65$\pm$0.08 & 10.09 & 7.67$\pm$0.14 & 6.22$\pm$0.17 & \textbf{10.10} & 5.82$\pm$0.21 & 4.21$\pm$0.16 \\
\midrule
\multicolumn{2}{@{}l}{Ouro-2.6B ($R{=}4$)} & \multicolumn{3}{c}{Speedup ($\times$)} & \multicolumn{2}{c}{Tok/s} & \multicolumn{4}{c}{Sampling ($p{=}0.7$)} \\
\cmidrule(lr){3-5} \cmidrule(lr){6-7} \cmidrule(l){8-11}
\multicolumn{2}{@{}l}{Schedule} & Greedy & $p{=}0.7$ & $p{=}0.9$ & Greedy & $p{=}0.7$ & Tok/rd & Rd/s & Hit\% & Fus.\% \\
\midrule
\multicolumn{2}{@{}l}{Single stage} & 6.12 & 5.49$\pm$0.02 & 4.87$\pm$0.04 & 463.1 & 413.6 & \textbf{7.13} & 58.0 & -- & -- \\
\addlinespace[1.5pt]
2 stages\hspace{3.5pt} & Separate & 7.19 & 6.21$\pm$0.06 & 5.42$\pm$0.07 & 534.6 & \textbf{461.8} & 7.07 & 65.3 & 80.4 & -- \\
 & 1 branch & 7.19 & 6.01$\pm$0.04 & 5.24$\pm$0.19 & 526.2 & 437.7 & 6.99 & 62.6 & 79.7 & 41.2 \\
 & 2 branches & 7.35 & 6.25$\pm$0.14 & 5.36$\pm$0.04 & 536.6 & 454.5 & 7.03 & 64.6 & 80.1 & 52.2 \\
\rowcolor{ldtint}  & \textbf{4 branches} & 7.43 & 6.27$\pm$0.17 & 5.46$\pm$0.09 & 552.6 & 460.8 & 6.98 & \textbf{66.0} & \textbf{80.5} & 60.6 \\
 & 6 branches & \textbf{7.53} & \textbf{6.29}$\pm$0.09 & \textbf{5.47}$\pm$0.02 & \textbf{554.5} & 459.1 & 6.96 & 65.9 & 80.4 & \textbf{63.3} \\
\bottomrule
\end{tabular}
\caption{Shared-AR 512-token ablations. ``Midpoint only'' keeps the scout without recheck, and Ouro fuses branches. Shading marks LoopDive, bold marks maxima, and sampling shows three-seed means, with $\pm$ SD on speedups.}
\label{tab:ablations}
\end{table*}

\begin{figure*}[!t]
\centering
\includegraphics[width=\textwidth]{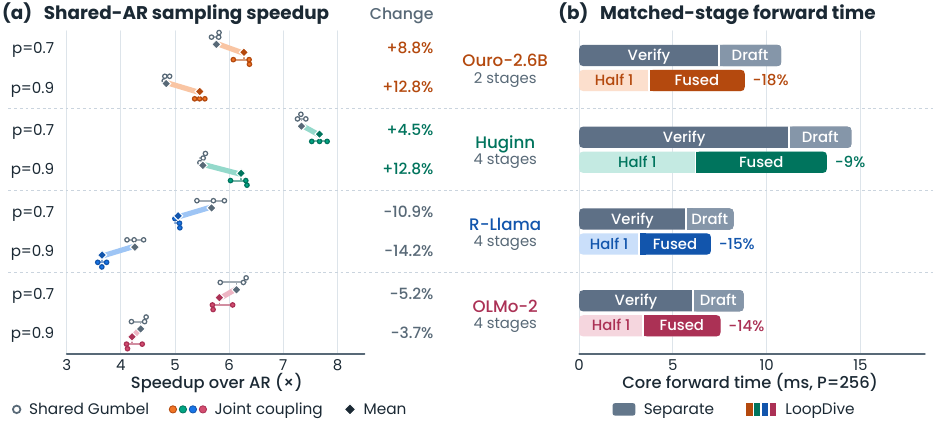}
\caption{(a) Three-seed online coupling comparison on the 512-token suite at $p{=}0.7$ and $p{=}0.9$ with fixed schedules and shared AR caches. On Ouro-2.6B, we report the strongest Shared Gumbel ranker. (b) Core forward time on isolated hit steps for separate and fused drafting with matched stage counts at $P{=}256$.}
\label{fig:ablations}
\end{figure*}

\subsection{Scheduling and Draft Reuse}
\label{sec:ablations}

Table~\ref{tab:ablations} measures what midpoint drafting adds beyond staggering blocks on the 512-token suite. On Ouro-2.6B, moving from one stage to two lifts greedy speedup from 6.12$\times$ to 7.19$\times$ even with separate drafting, and preparing four midpoint continuations reaches 7.43$\times$. Under sampling, widening the list past four adds little.

On R-Llama, adding the scout, midpoint draft, and recheck lifts four-stage folded refill from 8.26$\times$ to 9.35$\times$ greedy. Removing only the stage-end recheck slows greedy decoding on R-Llama and OLMo-2, whereas under sampling the extra check raises final agreement but lowers round rate enough to slow both models.

Huginn benefits from waiting until after the scout. Midpoint drafting reduces core forward time on every model (Figure~\ref{fig:ablations}b), yet post-scout drafting yields higher end-to-end speed on Huginn. At the main threshold, Huginn redrafts in 35 of every 100 release rounds, versus about five on R-Llama and OLMo-2.

A final match can conceal that wasted work. If the drafter proposes \texttt{tax} after \texttt{return total +}, a middle check changes \texttt{+} to \texttt{/}, and the final check confirms \texttt{/}, the decoder records a hit even though it already discarded \texttt{tax}. On Huginn at the main threshold, the task-averaged final hit rate is 83.4\%, yet only 23.8\% of verified blocks reuse a midpoint draft (Table~\ref{tab:app_samplers}). By contrast, on the full main suite \rlFullFusedReuse\% of verified sampled R-Llama blocks use midpoint drafts.

\subsection{Effects of Cross-Depth Coupling}
\label{sec:coupling_exp}

Fixing the schedule on R-Llama at threshold 0.7, independent checks reuse a midpoint draft on only 16.5\% of verified blocks, whereas joint coupling raises that share to \rlDirectFusedSeven\%. Independent draws waste drafts despite stable predictions, whereas coupling turns stability into reuse.

To isolate the sampling rule, Table~\ref{tab:app_coupling} gives rejection samplers identical drafts at each threshold, including 0.9. On Ouro-2.6B there, agreement rises from 79.3\% with tokenwise coupling to 82.7\% with joint coupling, recovering common boundary mass that separate slot decisions can miss.

Deep models test height retention. On fixed drafts, retention matches refresh in expected adjacent agreement while lifting three-check survival in every deep-model setting, from 48.2\% to 49.8\% on Huginn at 0.9. Online, among blocks checked three times, retention raises uninterrupted survival in every paired run with throughput near refresh.

Verification overhead also shapes speed. Joint coupling beats shared Gumbel on Ouro-2.6B and Huginn (Figure~\ref{fig:ablations}a). On R-Llama and OLMo-2, reuse is similar while shared Gumbel reaches 77.6 versus 65.8 rounds/s on R-Llama at 0.7 in Table~\ref{tab:app_samplers}.

\section{Conclusion}
\label{sec:conclusion}

Waiting for a verifier to settle the prefix delays drafting. LoopDive previews that boundary halfway through a verification stage and drafts in the remaining calls, raising throughput by completing blocks more often. A short list works well when a few prefixes are likely, whereas retaining a uniform height across checks preserves a single sampled prefix under high entropy with exact autoregressive sampling. Across four models, LoopDive beats matched LoopMax on geometric mean speedup in both modes. On OLMo-2, greedy gains over folded refill hold until acceptance drops. Starting early pays off when useful work survives until release.

\section*{Limitations}
\label{sec:limitations}

Our speculative evaluations decode single requests on dense models with fixed loop counts using one NVIDIA H200 per run. Under concurrent load, multi-request batching competes for the bandwidth-bound row budget used by fused drafts, and Table~\ref{tab:app_ar_batch} provides batched autoregressive references. Optimal stage widths and the balance between core forward savings and verification overhead may also vary across accelerators, vocabulary sizes, and model agreement profiles.

Our exact-sampling guarantee holds in exact arithmetic under causal full-depth target states and commitment independent of descendant previews. Standard BF16 serving introduces small finite-precision rounding differences relative to exact arithmetic, and extending our evaluation to additional model families, dynamic loop counts, and execution-based code benchmarks remains future work.

\section*{Ethical Considerations}
\label{sec:ethics}

LoopDive is an inference-time decoding method that preserves the underlying target distribution without modifying base model weights. While faster decoding lowers inference cost for both beneficial and harmful applications, LoopDive introduces no new capabilities or content risks beyond the looped models it accelerates. All experiments use public models and benchmarks and report only aggregate statistics.

\bibliography{references}

\clearpage
\appendix
\section{Boundary Sampling}
\label{app:proof}

We prove Theorems~\ref{thm:retain} and~\ref{thm:exact} with the notation in Table~\ref{tab:app_notation}.

\begin{table}[t]
\centering
\footnotesize
\renewcommand{\arraystretch}{1.14}
\setlength{\tabcolsep}{17.018pt}
\begin{tabular}{@{}ll@{}}
\toprule
Symbol & Meaning \\
\midrule
$x, y_{1:W}$ & Input prefix and draft block \\
$t,i$ & Check index and slot within the block \\
$q_i,p_{t,i}$ & Proposal and readout distributions \\
$\alpha_{t,i},r_{t,i}$ & Acceptance probability and emission law \\
$e=(j,z)$ & Accepted length and emitted token \\
$F_t,\mathcal D_t$ & Boundary law and region under its graph \\
$E_t,H_t$ & Sampled boundary and retained height \\
\midrule
$R,G$ & Recurrent depth and verification stages \\
$W$ & Number of proposals per block \\
$d,r$ & Calls per half-stage and per draft \\
$B,S$ & Draft branches and auxiliary blocks \\
$C$ & Budget for concurrent rows \\
$L$ & Rows in a block, including its anchor \\
$P,N,M$ & Prompt length, output cap and capacity \\
\bottomrule
\end{tabular}
\caption{Symbols for verification and execution.}
\label{tab:app_notation}
\end{table}

\subsection{Uninterrupted Agreement}

Let $\mu$ be counting measure on events times Lebesgue measure on heights. Drawing $E_1\sim F_1$ and then a uniform height below $F_1(E_1)$ gives density one with respect to $\mu$ on $\mathcal D_1$.

If $X_t$ is uniform on $\mathcal D_t$, the intersection retains density one. Both regions have unit measure, so the lost and gained areas are equal. Redistributing the lost mass uniformly over the gained area restores density one there. Identical regions require no redraw. Induction gives the required marginals.

Every redraw moves a point from a shrinking column to a growing one and hence changes its event. Thus uninterrupted agreement on $e$ from $a$ through $b$ is equivalent to starting in column $e$ with height below all its subsequent tops. In particular,
\begin{equation*}
\Pr(E_a=\cdots=E_b=e)=\min_{a\le t\le b}F_t(e).
\end{equation*}
Under any coupling, agreement on $e$ implies $E_t=e$ at each check. This proves optimality event by event. Summation gives Equation~\eqref{eq:keep} for every interval and extends to any fixed nonnegative weights on events and intervals.

\paragraph{Why refreshing the height loses drafts.}
For three checks, fix $e$ with $F_2(e)>0$. Given $E_2=e$, the chances of an incoming and an outgoing match are
\begin{equation*}
u=\min\left\{1,\frac{F_1(e)}{F_2(e)}\right\},
\quad
v=\min\left\{1,\frac{F_3(e)}{F_2(e)}\right\}.
\end{equation*}
Any redraw into $e$ lands above the old column. Thus $H_2<F_1(e)$ identifies incoming matches and $H_2<F_3(e)$ identifies outgoing matches. With one height the two tests are nested. Refreshing the height at the second check makes them independent. Writing $\rho_e=\Pr(E_1=E_3=e\mid E_2=e)$ gives
\begin{equation*}
\rho_e^{\rm keep}=\min\{u,v\},
\qquad \rho_e^{\rm refresh}=uv .
\end{equation*}
Retention strictly improves on refresh for this event precisely when $0<u,v<1$. Both neighbors must assign it positive mass below the middle value. In Figure~\ref{fig:overview}c, both rules match adjacent checks with probability $0.7$, while summing $F_2(e)\rho_e$ gives uninterrupted survival $0.5+0.2=0.7$ with retention versus $0.5^2/0.8+0.2^2/0.2=0.5125$ with refresh.

\paragraph{Block-cost identity and miss covariance.}
Let $M_1=\mathbf{1}[E_1\neq E_2]$ and $M_2=\mathbf{1}[E_2\neq E_3]$, and write $p_{ab}=\Pr(M_1=a,M_2=b)$. Both height retention and height refresh match adjacent marginals $p_{1\cdot}=\TV(F_1,F_2)$ and $p_{\cdot 1}=\TV(F_2,F_3)$. Raising uninterrupted survival $p_{00}$ by $\Delta=\sum_{e:\,F_2(e)>0} F_2(e)(\min\{u_e,v_e\}-u_e v_e)\ge 0$ therefore increases $p_{11}$ by $\Delta$ and decreases both $p_{01}$ and $p_{10}$ by $\Delta$. For any fixed outcome costs $\kappa(M_1,M_2)$ taking values $(c_{00},c_{01},c_{10},c_{11})$,
\begin{equation*}
\mathbb E^{\rm keep}[\kappa]-\mathbb E^{\rm refresh}[\kappa]
=\Delta(c_{00}+c_{11}-c_{01}-c_{10}).
\end{equation*}
For strictly subadditive miss penalties ($c_{00}+c_{11}<c_{01}+c_{10}$), expected cost drops whenever $\Delta>0$, and is unchanged when miss penalties add. Moreover, retention increases $\mathrm{Cov}(M_1,M_2)=p_{11}-p_{1\cdot}p_{\cdot 1}$ by $\Delta$, yet covariance need not become positive: for $F_1=(0.7,0.2,0.1)$, $F_2=(0.3,0.5,0.2)$, and $F_3=(0.0,0.9,0.1)$, we have $p_{1\cdot}=p_{\cdot 1}=0.4$, $p_{11}^{\rm refresh}=0.05$, and $p_{11}^{\rm keep}=0.10$, so $\Delta=+0.05$ while $\mathrm{Cov}^{\rm keep}(M_1,M_2)=0.10-0.16=-0.06<0$.

\subsection{Coupling Lengths Separately}
\label{app:separation}

Suppose we couple the two accepted lengths and then, conditional on this pair, require each token to have the emission law for its own length alone. This restriction can reduce agreement even with optimal coupling at both steps.

A one-token draft proposes $a$ with certainty. The two checks accept with probabilities $u$ and $v$, where $0<v<u<1$. Both emit $b$ on rejection. On acceptance, the first check emits bonus $c$ with probability $v/u$ and $d$ otherwise. The second always emits $c$. The joint laws are
\begin{equation*}
\begin{array}{c|ccc}
 & (0,b)&(1,c)&(1,d)\\
\hline
\text{Early}&1-u&v&u-v\\
\text{Late}&1-v&v&0
\end{array}
\end{equation*}
Joint coupling achieves $1-u+v$. With the restriction above, both checks accept with probability at most $v$, and their bonuses then agree with probability $v/u$. Joint rejection contributes at most $1-u$. The resulting maximum $1-u+v^2/u$ is strictly smaller. Allowing emissions to depend on both lengths removes the restriction \citep[Theorem~5]{doeblin}: couple lengths maximally and emit $(b,b)$ on joint rejection, $(c,c)$ on joint acceptance, and $(d,b)$ otherwise.

\subsection{Autoregressive Sampling}

Condition on the initial target states. Give each potential block independent proposal and verification draws, with ancestors unable to read descendants' draws. For any block reaching release, ancestor history and the realized draft fix both its number of checks $m$ and $F_1,\ldots,F_m$. By Theorem~\ref{thm:retain}, the final boundary has law $F_m$, matching a sequential modified rejection scan.

The scan reaches slot $i$ based solely on earlier proposals and decisions. Conditional on this history, let $p$ be the full-depth target law and $q$ the actual conditional proposal law. Averaging over the proposal, acceptance and correction yield
\begin{equation}
\label{eq:residual}
\min\{p(z),q(z)\}+\pos{p(z)-q(z)}=p(z).
\end{equation}
Acceptance advances to the next slot with the accepted prefix, rejection ends the block with a correction, and full acceptance emits a bonus directly from the target \citep{leviathan,chen}. Only ancestor decisions determine whether a block reaches release, so surviving blocks were drafted on the actually committed prefix without selection on their own draws. Induction establishes exact autoregressive sampling, including deterministic stopping rules on released tokens. In greedy mode, matching full-depth argmaxes at each step recovers greedy autoregressive decoding.

\subsection{Finite Cache Capacity}
\label{app:capacity}

Switching to AR based on the committed prefix is safe, whereas discarding pending blocks based on their own tentative previews can bias output (redrawing a fair coin only on tails yields heads with probability $3/4$).

In the four-stage schedule with $L=W+1$, prompt length $P$, and generation cap $N$ (including the first output token), the conservative guard checks only the oldest committed anchor index $a_{\rm old}$ against the worst-case pipeline span: $a_{\rm old}+5L+4 \ge M$. When $M \ge P+N+5L+3$, this guard never fires in steady state. If it fires near capacity, the decoder completes only the oldest block and finishes in AR mode, so the switch never depends on younger previews.

\section{Execution and Cache Management}
\label{app:execution}

Algorithm~\ref{alg:tick} gives one steady-state sampling step for the schedules in Table~\ref{tab:app_schedules} (with $B{=}1$ whenever a scout is active). Each stack in Figure~\ref{fig:overview}a contains an anchor and 24 proposals or masks, bringing R-Llama from 125 to 150 rows.

\begin{algorithm}[!t]
\caption{One Steady-State LoopDive Step}
\label{alg:tick}
\begin{algorithmic}[1]
\REQUIRE Active blocks $\mathcal{B}_1,\dots,\mathcal{B}_G$, half-stage $d$, draft calls $r\le d$, branches $B$, scout flag $S\in\{0,1\}$
\STATE Advance $\mathcal{B}_1,\dots,\mathcal{B}_G$ through $d$ calls, plus scout if $S=1$
\IF{$S=0$}
  \STATE Shortlist $B$ candidate boundaries $(j_b,z_b)$ from depth-$d$ readout of $\mathcal{B}_G$
\ELSE
  \STATE Draw $(e_G,h_G)\sim\mathrm{Unif}(\mathcal D^{(d)})$ from scout readout of $\mathcal{B}_G$
\ENDIF
\STATE Run $d$ fused calls on $\mathcal{B}_1,\dots,\mathcal{B}_G$, the scout (if $S=1$), and $B$ isolated draft branches (exiting draft after $r$ calls)
\STATE Update $\mathcal{B}_1$ at depth $R$ via Eq.~\eqref{eq:update} and emit $y_{1:j}z$ up to stop
\IF{termination reached}
  \STATE Finish decoding
\ELSIF{oldest boundary $e_1$ changed}
  \STATE Discard $\mathcal{B}_2,\dots,\mathcal{B}_G$ and run folded refill
\ELSE
  \IF{$S=0$}
    \STATE Draw $(e_G,h_G)\sim\mathrm{Unif}(\mathcal D^{(2d)})$
  \ELSE
    \STATE Update $(e_G,h_G)$ at depth $2d$ via Eq.~\eqref{eq:update}
  \ENDIF
  \STATE Promote the matching branch or draft afresh, then shift the queue
\ENDIF
\end{algorithmic}
\end{algorithm}

\begin{table*}[t]
\centering
\small
\renewcommand{\arraystretch}{1.08}
\setlength{\tabcolsep}{8.703pt}
\begin{tabular}{@{}lrrrrrrrrll@{}}
\toprule
Model & $R$ & $W$ & $G$ & $d$ & $r$ & $B$ & $S$ & Peak rows & Check depths & Drafter \\
\midrule
Ouro-2.6B & 4 & 15 & 2 & 1 & 1 & 4 & 0 & 96 & $2\to4$ & Released LoopMax \\
Ouro-1.4B & 4 & 15 & 2 & 1 & 1 & 4 & 0 & 96 & $2\to4$ & Released LoopMax \\
Recurrent-Llama-3.2 & 32 & 24 & 4 & 4 & 4 & 1 & 1 & 150 & $4\to8\to32$ & Tied 4-pass drafter \\
Huginn-3.5B & 32 & 15 & 4 & 4 & 2 & 1 & 1 & 96 & $4\to8\to32$ & Released LoopMax \\
Recurrent-OLMo-2 & 32 & 24 & 4 & 4 & 4 & 1 & 1 & 150 & $4\to8\to32$ & Tied 4-pass drafter \\
\bottomrule
\end{tabular}
\caption{Steady-state schedules. Peak rows include anchors and scout, deep models use shorter check sequences during refill, and Huginn runs two draft passes before finishing its output layers at stage end.}
\label{tab:app_schedules}
\end{table*}

\subsection{Visibility and Recovery}

Final checks require causal states at the exact committed positions and depths. The anchor and $j$ accepted proposals supply $j+1$ verified key and value rows, and token $z$ anchors the next block. Each draft reads its own prefix and attends bidirectionally within its block while masking sibling branches.

In Figure~\ref{fig:overview}b, KV denotes cached prefixes before B1. Each blue segment in a draft row represents four live B2 keys. D2 reads eight ($j=7$) and matches both $j$ and $z$ at depth two. The depth-one ranker ranks up to four emission candidates per slot and renormalizes locally under sampling, approximating the ideal top-$B$ list solely for draft allocation without affecting verification. In greedy mode it reserves one branch for the greedy boundary and floors survival factors to preserve alternatives. At depth two we project only the winning branch through the output head, drafting separately on a miss.

On deep models, the scout runs causally on the newest block using last-loop and output-layer states before its anchor, including provisional scout entries for pending blocks. At the midpoint, it stages initial-layer states plus provisional depth-four last-loop and output-layer states from that anchor onward, so only the successor drafter reads them in that step. Verification never reads provisional scout states: the oldest block reads committed states before its anchor, while younger blocks read exact-depth causal states from earlier stages. Final verification overwrites the oldest block's provisional entries and advances the committed cache length, discarding entries beyond it on a mismatch. After a mismatch, folded refill rebuilds three pending blocks in three stage advances plus drafting instead of six, previewing at depth eight during refill and four in steady state.

\subsection{Kernels and Memory Layout}

Prefix products of slot acceptance rates yield the stopping law. Testing $H_t<F_{t+1}(E_t)$ requires only one conditional emission row, while a miss materializes both joint tables to sample from their positive difference. Nucleus truncation uses a Triton small-support fast path with radix fallback, FP64 row-sum normalization, and FP64 inverse-CDF sampling. Huginn groups core KV banks by layer, indexed by iteration, with interleaved rotary embeddings.

\section{Evaluation Protocol}
\label{app:setup}

Tables~\ref{tab:app_benchmarks} and~\ref{tab:app_baselines} list workloads and settings on an NVIDIA H200. Within each model, mode, and seed, all methods in Table~\ref{tab:main_4model} share initial prompts and AR caches. MT-Bench times both turns, with each decoder's first response forming its second prompt. On R-Llama, LoopMax reached our 16-block cap without falling back to eager execution.

\begin{table}[t]
\centering
\footnotesize
\setlength{\tabcolsep}{11.5pt}
\begin{tabular}{@{}lrr@{}}
\toprule
Task & Full & R-Llama \\
\midrule
GSM8K & 128 & 128 \\
MATH500 & 128 & 128 \\
AIME 2025 & 30 & -- \\
HumanEval & 164 & 164 \\
MBPP & 128 & 128 \\
BBH & 128 & 128 \\
MT-Bench (2-turn) & 80 & -- \\
\midrule
\textbf{Total} & \textbf{786} & \textbf{676} \\
\bottomrule
\end{tabular}
\caption{Prompts per task. Each MT-Bench prompt starts two turns.}
\label{tab:app_benchmarks}
\end{table}

\begin{table}[t]
\centering
\footnotesize
\setlength{\tabcolsep}{3.1pt}
\begin{tabular}{@{}lccc@{}}
\toprule
Baseline setting & Ouro & R-Llama & Huginn \\
\midrule
LoopSpec proposal depths & 1, 2 & 2, 8 & 4, 8 \\
Floodgates window size & 12 & 32 & 32 \\
Floodgates refinement budget & 0 & 24 & 24 \\
CPD width and budget & -- & 32, 24 & 32, 24 \\
Core steps per refinement & -- & 1 & 2 \\
LoopMax extension threshold & 8 & 8 & 8 \\
LoopMax shallow check depth & 1 & 8 & 8 \\
LoopMax maximum blocks & 16 & 16 & 16 \\
\bottomrule
\end{tabular}
\caption{Baseline settings for the main suite in the shared runtime. Dashes mark inapplicable or unevaluated settings.}
\label{tab:app_baselines}
\end{table}

\begin{table}[t]
\centering
\footnotesize
\setlength{\tabcolsep}{3.3600pt}
\begin{tabular}{lrrrr}
\toprule
Runtime / Method & AR & SD & Micro & Geo. \\
\midrule
LoopMax (HF eager) & 19.7 & 132.4 & 6.71$\times$ & -- \\
LoopMax (CUDA Graph) & 82.2 & 641.9 & 7.81$\times$ & 8.43$\times$ \\
\rowcolor{ldtint} LoopDive (CUDA Graph) & 82.3 & 760.1 & 9.24$\times$ & 10.00$\times$ \\
\bottomrule
\end{tabular}
\caption{Ouro-2.6B throughput on 24 prompts (512-token greedy). Eager stops at EOS or the cap, while graph runs also apply task stop strings.}
\label{tab:app_calib}
\end{table}

\paragraph{Prompts and scoring.}
In the main suite, we subsample GSM8K, MATH500, BBH, and MBPP with seed 0, using three examples on GSM8K and BBH, four on MATH500, and zero-shot AIME. BBH subtasks are pooled before sampling, and sanitized MBPP prompts include the first assertion. Math and BBH use rule-based answer matching. HumanEval and MBPP report static Python syntax validity (\texttt{ast.parse}) without host code execution.

\paragraph{Drafters.}
LoopMax and LoopDive reuse released LoopMax drafters on Ouro and Huginn, while Floodgates and CPD use released Floodgates weights. Under sampling, CPD reuses one per-cycle exponential race table across seeding and refinement, and both are timed separately even in greedy mode. R-Llama and OLMo-2 tie attention projections and the input adapter across four draft passes, trained on 34,348 and 26,448 target rollouts from screened Open-PerfectBlend prompts \citep{openperfectblend} with loss $0.9\,\ell_1+0.1\,\text{CE}$ and decaying slot weights (400 extra rollouts held out per model, 160 for checkpoint selection).

\paragraph{Timing and calibration.}
Timings exclude prefill, the first token, and host stop checks (including stop checks shifts geometric mean speedup by under 0.7\% in a separate audit on Ouro-2.6B and R-Llama). Table~\ref{tab:app_calib} compares our CUDA Graph runtime with the authors' eager LoopMax code on 24 Ouro-2.6B prompts (eight each from GSM8K, MATH500, and HumanEval), where Micro divides pooled speculative by pooled AR throughput.

\paragraph{Aggregation.}
For a fixed seed, let $T_t$ and $D_t$ denote generated tokens and decoding seconds on task $t$, with $v_t=T_t/D_t$ and AR rate $v_t^{\rm AR}$. Across $n$ tasks,
\begin{equation*}
\mathrm{Geo}=\left(\prod_{t=1}^n\frac{v_t}{v_t^{\rm AR}}\right)^{1/n},
\qquad
\mathrm{Tok/s}=\frac{\sum_t T_t}{\sum_t D_t}.
\end{equation*}
We average over the three sampling seeds in Table~\ref{tab:app_seeds}. A round is a LoopSpec final check, a Floodgates/CPD/LoopMax emission, a LoopDive final check, or an AR fallback token. The identity $(\text{Tok/rd})\cdot(\text{Rd/s})=\text{Tok/s}$ holds within a run. We report sample standard deviations across seeds. For $\tau$, we divide pre-truncation committed tokens by equivalent target passes, charging only unshared draft weights in fused layers.

\section{Output Rates and Task Weights}
\label{app:results}

Tables~\ref{tab:app_cadence} and~\ref{tab:app_sampling_std} report output rates, hit rates, and per-task sampling standard deviations. LoopDive leads the Table~\ref{tab:main_4model} baselines on all \nSeedWins{} model--seed pairs (Table~\ref{tab:app_seeds}). For Ouro-1.4B, weighting tasks by AR token counts preserves the pooled throughput ranking. Excluding MT-Bench reverses it (Table~\ref{tab:app_sensitivity}).

\begin{table*}[p]
\centering
\footnotesize
\renewcommand{\arraystretch}{0.95}
\setlength{\tabcolsep}{7.3800pt}
\begin{tabular}{llrrrrrrrr}
\toprule
 & & \multicolumn{4}{c}{Greedy ($T{=}0$)} & \multicolumn{4}{c}{Nucleus sampling ($T{=}1, p{=}0.7$)} \\
\cmidrule(lr){3-6} \cmidrule(l){7-10}
Model & Method & Tok/rd & Rd/s & Tok/s & Hit (\%) & Tok/rd & Rd/s & Tok/s & Hit (\%) \\
\midrule
Ouro-2.6B & LoopMax & 12.20 & 45.0 & 548.6 & -- & 10.07 & 44.6 & 449.4 & -- \\
 & \cellcolor{ldtint}\textbf{LoopDive} & \cellcolor{ldtint}8.65 & \cellcolor{ldtint}73.7 & \cellcolor{ldtint}637.3 & \cellcolor{ldtint}82.7 & \cellcolor{ldtint}7.67 & \cellcolor{ldtint}65.5 & \cellcolor{ldtint}502.3 & \cellcolor{ldtint}81.3 \\
\midrule
Ouro-1.4B & LoopMax & 9.71 & 94.2 & 914.5 & -- & 8.04 & 87.1 & 699.7 & -- \\
 & \cellcolor{ldtint}\textbf{LoopDive} & \cellcolor{ldtint}7.41 & \cellcolor{ldtint}122.7 & \cellcolor{ldtint}909.0 & \cellcolor{ldtint}76.9 & \cellcolor{ldtint}6.68 & \cellcolor{ldtint}100.0 & \cellcolor{ldtint}668.0 & \cellcolor{ldtint}73.8 \\
\midrule
R-Llama & LoopMax & 20.84 & 37.5 & 781.2 & -- & 12.33 & 35.7 & 439.7 & -- \\
 & \cellcolor{ldtint}\textbf{LoopDive} & \cellcolor{ldtint}10.41 & \cellcolor{ldtint}104.2 & \cellcolor{ldtint}1083.9 & \cellcolor{ldtint}98.2 & \cellcolor{ldtint}8.19 & \cellcolor{ldtint}70.1 & \cellcolor{ldtint}574.3 & \cellcolor{ldtint}97.8 \\
\midrule
Huginn-3.5B & LoopMax & 18.31 & 17.9 & 327.0 & -- & 10.68 & 20.0 & 213.7 & -- \\
 & \cellcolor{ldtint}\textbf{LoopDive} & \cellcolor{ldtint}9.31 & \cellcolor{ldtint}41.3 & \cellcolor{ldtint}384.2 & \cellcolor{ldtint}88.3 & \cellcolor{ldtint}7.25 & \cellcolor{ldtint}35.3 & \cellcolor{ldtint}256.2 & \cellcolor{ldtint}85.3 \\
\bottomrule
\end{tabular}
\caption{Matched-drafter output rates on the main suite. Within each run, multiplying tokens per round by rounds per second gives pooled throughput. Hit averages final agreement rates equally across tasks on steps that continue generation. Under sampling, R-Llama reuses a midpoint draft on \rlFullFusedReuse\% of verified blocks.}
\label{tab:app_cadence}

\medskip
\footnotesize
\renewcommand{\arraystretch}{0.92}
\setlength{\tabcolsep}{9.9556pt}
\begin{tabular}{llrrrrrrr}
\toprule
Model & Method & GSM & MATH & AIME & HE & MBPP & BBH & MT \\
\midrule
Ouro-2.6B & LoopSpec & 0.02 & 0.02 & 0.01 & 0.01 & 0.03 & 0.01 & 0.02 \\
 & Floodgates & 0.10 & 0.08 & 0.09 & 0.05 & 0.33 & 0.03 & 0.11 \\
 & LoopMax & 0.08 & 0.27 & 0.51 & 0.36 & 0.11 & 0.14 & 0.18 \\
 & \cellcolor{ldtint}LoopDive & \cellcolor{ldtint}0.26 & \cellcolor{ldtint}0.21 & \cellcolor{ldtint}0.29 & \cellcolor{ldtint}0.28 & \cellcolor{ldtint}0.41 & \cellcolor{ldtint}0.06 & \cellcolor{ldtint}0.11 \\
\midrule
Ouro-1.4B & LoopSpec & 0.02 & 0.04 & 0.03 & 0.00 & 0.01 & 0.01 & 0.01 \\
 & Floodgates & 0.03 & 0.05 & 0.13 & 0.02 & 0.07 & 0.07 & 0.01 \\
 & LoopMax & 0.20 & 0.21 & 0.18 & 0.08 & 0.04 & 0.12 & 0.12 \\
 & \cellcolor{ldtint}LoopDive & \cellcolor{ldtint}0.13 & \cellcolor{ldtint}0.04 & \cellcolor{ldtint}0.32 & \cellcolor{ldtint}0.09 & \cellcolor{ldtint}0.07 & \cellcolor{ldtint}0.20 & \cellcolor{ldtint}0.06 \\
\midrule
R-Llama & LoopSpec & 0.06 & 0.06 & -- & 0.03 & 0.16 & 0.02 & -- \\
 & Floodgates & 0.24 & 0.08 & -- & 0.11 & 0.22 & 0.16 & -- \\
 & CPD & 0.42 & 0.01 & -- & 0.18 & 0.19 & 0.04 & -- \\
 & LoopMax & 0.06 & 0.37 & -- & 0.50 & 0.73 & 0.32 & -- \\
 & \cellcolor{ldtint}LoopDive & \cellcolor{ldtint}0.14 & \cellcolor{ldtint}0.58 & \cellcolor{ldtint}-- & \cellcolor{ldtint}0.44 & \cellcolor{ldtint}0.67 & \cellcolor{ldtint}0.22 & \cellcolor{ldtint}-- \\
\midrule
Huginn-3.5B & LoopSpec & 0.22 & 0.07 & 0.02 & 0.02 & 0.12 & 0.01 & 0.06 \\
 & Floodgates & 0.29 & 0.33 & 0.45 & 0.02 & 0.50 & 0.64 & 0.06 \\
 & CPD & 0.07 & 0.12 & 0.11 & 0.04 & 0.41 & 0.17 & 0.11 \\
 & LoopMax & 0.55 & 0.59 & 0.98 & 0.30 & 0.59 & 0.06 & 0.10 \\
 & \cellcolor{ldtint}LoopDive & \cellcolor{ldtint}0.43 & \cellcolor{ldtint}0.52 & \cellcolor{ldtint}0.86 & \cellcolor{ldtint}0.15 & \cellcolor{ldtint}1.85 & \cellcolor{ldtint}0.62 & \cellcolor{ldtint}0.34 \\
\bottomrule
\end{tabular}
\caption{Sample standard deviations of per-task speedup across the three sampling seeds ($T{=}1$, $p{=}0.7$) for each method in Table~\ref{tab:main_4model}.}
\label{tab:app_sampling_std}

\medskip
\footnotesize
\renewcommand{\arraystretch}{0.95}
\setlength{\tabcolsep}{9.4pt}
\begin{tabular}{@{}llrrrrrrr@{}}
\toprule
 & & \multicolumn{2}{c}{Seed 101} & \multicolumn{2}{c}{Seed 202} & \multicolumn{2}{c}{Seed 303} & \\
\cmidrule(lr){3-4} \cmidrule(lr){5-6} \cmidrule(lr){7-8}
Model & Baseline & Base & LoopDive & Base & LoopDive & Base & LoopDive & Min. gain (\%) \\
\midrule
Ouro-2.6B & LoopMax & 5.88 & 6.85 & 5.80 & 7.05 & 6.09 & 6.67 & +9.5 \\
Ouro-1.4B & LoopMax & 4.98 & 5.17 & 4.92 & 5.10 & 5.07 & 5.16 & +1.7 \\
R-Llama & LoopMax & 6.08 & 7.40 & 5.81 & 7.85 & 5.82 & 7.65 & +21.7 \\
Huginn-3.5B & LoopMax & 7.38 & 8.66 & 7.17 & 9.23 & 7.42 & 8.52 & +14.9 \\
\bottomrule
\end{tabular}
\caption{Geometric mean speedups under nucleus sampling by seed. The last column gives the smallest relative gain over the leading baseline across the three seeds.}
\label{tab:app_seeds}
\medskip
\footnotesize
\setlength{\tabcolsep}{12.2pt}
\begin{tabular}{@{}llrrrr@{}}
\toprule
Mode & Method & MT time (\%) & All tasks (tok/s) & Fixed AR mix (tok/s) & Without MT (tok/s) \\
\midrule
Greedy & LoopMax & 46.2 & 914.5 & 915.7 & 1153.5 \\
Greedy & LoopDive & 49.7 & 909.0 & 907.4 & 1229.8 \\
Sampling & LoopMax & 45.4 & 699.7 & 701.1 & 891.5 \\
Sampling & LoopDive & 50.6 & 668.0 & 677.4 & 922.3 \\
\bottomrule
\end{tabular}
\caption{Pooled throughput on Ouro-1.4B under different task weights. MT time is the share of decoding time spent on MT-Bench. Fixed AR mix weights each task by the AR token count.}
\label{tab:app_sensitivity}

\end{table*}

\section{Boundary Diagnostics}
\label{app:diagnostics}

Table~\ref{tab:app_coverage} evaluates eight consecutive blocks on eight prompts each from GSM8K, MATH500, and HumanEval (\diagProbes{} blocks per model), using causal states at positive depths and a draft-logit proxy at depth zero on Ouro. For a top-$B$ list $A$ under $F$ and an optimal list $A'$ under $F'$, $F(A')\le F(A)$ implies $F'(A')-F'(A)\le 2\TV(F,F')$, while perfect coverage ($F'(A)=1$) requires $H(F')\le\log B$. By contrast, coupling retains $1-\TV(F,F')$ at any entropy.

Table~\ref{tab:app_coupling} evaluates coupling offline across checks (2$\to$4 on Ouro, and 4$\to$8 scout previews on exact AR prefix KV before depth-32 verification on deep models), drawing four drafts per eligible anchor ($n$ blocks total) with equal prompt weights. Here 2-Miss is the rate of dual-transition misses, rejection methods share drafts, and Shared Gumbel uses separate drafts with position-indexed Philox noise \citep{philox,gumbel}.

\begin{table*}[p]
\centering
\small
\setlength{\tabcolsep}{10.206pt}
\begin{tabular}{@{}llrrrrrr@{}}
\toprule
Model & Depths & Perplexity & List 1 (\%) & List 4 (\%) & Overlap (\%) & Observed (\%) & To final (\%) \\
\midrule
Ouro-2.6B & 0 to 1 & 2.09 & 0.5 & 1.6 & 0.4 & 1.0 & 58.3 \\
Ouro-2.6B & 1 to 2 & 3.22 & 58.3 & 77.1 & 61.6 & 65.6 & 82.3 \\
R-Llama & 4 to 8 & 2.64 & 67.2 & 88.0 & 86.6 & 88.0 & 96.6 \\
OLMo-2 & 4 to 8 & 2.27 & 68.2 & 88.5 & 89.1 & 91.1 & 96.4 \\
\bottomrule
\end{tabular}
\caption{Boundary diagnostics at $p{=}0.7$, using causal states at positive depths and a draft-logit proxy at depth zero on Ouro. Perplexity is the exponential of mean initial entropy, lists report empirical coverage at the second check, Overlap is mean $1-\TV$, Observed is empirical agreement, and To final is the overlap of the second and final laws.}
\label{tab:app_coverage}
\bigskip
\scriptsize
\setlength{\tabcolsep}{2.6250pt}
\begin{tabular}{llrrrrrr}
\toprule
Model ($p$, $n$) & Method & $1{\to}2$ (\%) & $2{\to}3$ (\%) & 3-Way (\%) & 2-Miss (\%) & Theory (\%) & Keep$-$Ref. \\
\midrule
Ouro-2.6B (0.7, 464) & Independent & 62.53$\pm$3.05 & -- & -- & -- & -- & -- \\
 & Shared unif. & 80.51$\pm$2.46 & -- & -- & -- & -- & -- \\
 & Tokenwise & 81.80$\pm$2.20 & -- & -- & -- & -- & -- \\
\rowcolor{ldtint}  & \textbf{Joint (keep)} & \textbf{83.28}$\pm$2.20 & -- & -- & -- & 83.11 & -- \\
 & Gumbel$^*$ & 78.32$\pm$3.04 & -- & -- & -- & -- & -- \\
\midrule
Ouro-2.6B (0.9, 488) & Independent & 56.28$\pm$3.31 & -- & -- & -- & -- & -- \\
 & Shared unif. & 76.29$\pm$2.66 & -- & -- & -- & -- & -- \\
 & Tokenwise & 79.29$\pm$2.26 & -- & -- & -- & -- & -- \\
\rowcolor{ldtint}  & \textbf{Joint (keep)} & \textbf{82.71}$\pm$1.88 & -- & -- & -- & 82.16 & -- \\
 & Gumbel$^*$ & 79.62$\pm$2.29 & -- & -- & -- & -- & -- \\
\midrule
R-Llama (0.7, 388) & Independent & 61.79$\pm$4.55 & 62.53$\pm$4.64 & 51.78$\pm$5.29 & 27.46$\pm$4.01 & -- & -- \\
 & Shared unif. & 92.40$\pm$1.74 & 96.26$\pm$0.93 & 90.94$\pm$1.85 & 2.29$\pm$0.79 & -- & -- \\
 & Tokenwise & 94.57$\pm$1.23 & 97.74$\pm$0.69 & 93.65$\pm$1.27 & 1.33$\pm$0.61 & -- & -- \\
 & Joint (refresh) & 94.62$\pm$1.21 & 97.79$\pm$0.62 & 93.51$\pm$1.31 & 1.10$\pm$0.53 & 93.75 & (+0.39 th) \\
\rowcolor{ldtint}  & \textbf{Joint (keep)} & 94.62$\pm$1.21 & 97.81$\pm$0.64 & \textbf{93.88$\pm$1.26} & 1.45$\pm$0.58 & 94.14 & \textbf{+0.38}$\pm$0.14 \\
 & Gumbel$^*$ & 94.97$\pm$1.58 & 99.35$\pm$0.36 & 94.76$\pm$1.57 & 0.43$\pm$0.30 & -- & -- \\
\midrule
R-Llama (0.9, 400) & Independent & 47.98$\pm$3.27 & 48.06$\pm$3.23 & 37.05$\pm$3.49 & 41.01$\pm$3.09 & -- & -- \\
 & Shared unif. & 89.64$\pm$1.22 & 94.19$\pm$0.99 & 87.49$\pm$1.37 & 3.66$\pm$0.82 & -- & -- \\
 & Tokenwise & 94.19$\pm$0.77 & 97.59$\pm$0.34 & 92.76$\pm$0.79 & 0.99$\pm$0.22 & -- & -- \\
 & Joint (refresh) & 95.48$\pm$0.53 & 97.96$\pm$0.23 & 93.71$\pm$0.62 & 0.27$\pm$0.07 & 93.39 & (+0.60 th) \\
\rowcolor{ldtint}  & \textbf{Joint (keep)} & 95.48$\pm$0.53 & 98.03$\pm$0.22 & \textbf{94.28$\pm$0.48} & 0.78$\pm$0.15 & 94.00 & \textbf{+0.58}$\pm$0.24 \\
 & Gumbel$^*$ & 93.68$\pm$1.37 & 98.54$\pm$0.65 & 93.06$\pm$1.35 & 0.83$\pm$0.50 & -- & -- \\
\midrule
Huginn-3.5B (0.7, 436) & Independent & 37.97$\pm$3.72 & 57.90$\pm$4.14 & 30.14$\pm$4.08 & 34.27$\pm$3.68 & -- & -- \\
 & Shared unif. & 47.42$\pm$3.46 & 79.44$\pm$2.27 & 42.13$\pm$3.54 & 15.27$\pm$1.97 & -- & -- \\
 & Tokenwise & 50.92$\pm$3.14 & 82.51$\pm$1.88 & 45.79$\pm$3.22 & 12.37$\pm$1.66 & -- & -- \\
 & Joint (refresh) & 53.91$\pm$2.96 & 83.59$\pm$1.60 & 47.03$\pm$3.01 & 9.53$\pm$1.19 & 47.88 & (+1.07 th) \\
\rowcolor{ldtint}  & \textbf{Joint (keep)} & 53.91$\pm$2.96 & 83.66$\pm$1.63 & \textbf{48.21$\pm$3.03} & 10.64$\pm$1.24 & 48.95 & \textbf{+1.18}$\pm$0.44 \\
 & Gumbel$^*$ & 50.20$\pm$3.21 & 83.66$\pm$2.43 & 44.40$\pm$3.56 & 10.55$\pm$2.31 & -- & -- \\
\midrule
Huginn-3.5B (0.9, 452) & Independent & 30.85$\pm$3.36 & 44.82$\pm$4.39 & 22.02$\pm$3.77 & 46.35$\pm$3.91 & -- & -- \\
 & Shared unif. & 44.19$\pm$2.58 & 75.50$\pm$2.50 & 38.57$\pm$2.90 & 18.88$\pm$1.96 & -- & -- \\
 & Tokenwise & 50.26$\pm$2.35 & 80.66$\pm$2.22 & 43.83$\pm$2.68 & 12.91$\pm$1.57 & -- & -- \\
 & Joint (refresh) & 55.19$\pm$2.20 & 83.47$\pm$2.00 & 48.23$\pm$2.56 & 9.57$\pm$1.34 & 47.69 & (+1.78 th) \\
\rowcolor{ldtint}  & \textbf{Joint (keep)} & 55.19$\pm$2.20 & 83.21$\pm$1.90 & \textbf{49.76$\pm$2.43} & 11.36$\pm$1.39 & 49.47 & \textbf{+1.53}$\pm$0.36 \\
 & Gumbel$^*$ & 51.04$\pm$3.73 & 78.12$\pm$2.74 & 42.58$\pm$3.49 & 13.41$\pm$2.22 & -- & -- \\
\midrule
OLMo-2 (0.7, 408) & Independent & 61.15$\pm$2.96 & 61.88$\pm$3.15 & 50.29$\pm$3.52 & 27.27$\pm$2.65 & -- & -- \\
 & Shared unif. & 93.26$\pm$0.97 & 96.74$\pm$0.68 & 92.16$\pm$1.07 & 2.16$\pm$0.59 & -- & -- \\
 & Tokenwise & 95.00$\pm$0.81 & 97.44$\pm$0.53 & 93.90$\pm$0.87 & 1.46$\pm$0.44 & -- & -- \\
 & Joint (refresh) & 95.41$\pm$0.63 & 98.26$\pm$0.40 & 94.43$\pm$0.73 & 0.76$\pm$0.31 & 94.38 & (+0.39 th) \\
\rowcolor{ldtint}  & \textbf{Joint (keep)} & 95.41$\pm$0.63 & 98.09$\pm$0.40 & \textbf{94.79$\pm$0.71} & 1.29$\pm$0.35 & 94.76 & \textbf{+0.36}$\pm$0.15 \\
 & Gumbel$^*$ & 93.68$\pm$1.27 & 97.29$\pm$0.93 & 92.85$\pm$1.33 & 1.87$\pm$0.74 & -- & -- \\
\midrule
OLMo-2 (0.9, 416) & Independent & 48.06$\pm$3.03 & 48.06$\pm$3.09 & 36.86$\pm$3.22 & 40.74$\pm$2.95 & -- & -- \\
 & Shared unif. & 88.19$\pm$1.05 & 93.28$\pm$0.94 & 86.29$\pm$1.28 & 4.82$\pm$0.71 & -- & -- \\
 & Tokenwise & 94.09$\pm$0.54 & 97.41$\pm$0.34 & 92.94$\pm$0.59 & 1.45$\pm$0.32 & -- & -- \\
 & Joint (refresh) & 94.64$\pm$0.46 & 97.94$\pm$0.32 & 93.14$\pm$0.51 & 0.56$\pm$0.28 & 92.89 & (+0.76 th) \\
\rowcolor{ldtint}  & \textbf{Joint (keep)} & 94.64$\pm$0.46 & 97.55$\pm$0.36 & \textbf{93.63$\pm$0.48} & 1.45$\pm$0.36 & 93.65 & \textbf{+0.49}$\pm$0.22 \\
 & Gumbel$^*$ & 92.92$\pm$1.33 & 97.29$\pm$0.77 & 92.08$\pm$1.37 & 1.87$\pm$0.61 & -- & -- \\
\bottomrule
\end{tabular}
\caption{Offline coupling with prompt-level SE over 29--32 prompts. Rejection methods share drafts with 16 verification repeats per block, while $^*$Shared Gumbel runs one verification trial per separate Gumbel draft. On deep models, survival under retention agrees with theory within 1 SE and the paired gain over refresh within 1.3 SE. Bold marks the best shared-draft agreement across all checks.}
\label{tab:app_coupling}
\end{table*}

\section{Ablations, Scaling, and System Overhead}
\label{app:ablations}

\paragraph{Output length and draft quality.}
Table~\ref{tab:app_caps} varies the output cap on 48 fixed prompts per model with shared AR caches at each cap. Table~\ref{tab:app_autopsy} probes fixed offsets on AR trajectories, replacing the last $W$ prefix entries with provisional scout KV for drafting and restoring exact KV for verification. For each probe, 12g Rep.\ measures the fraction of repeated 12-grams in up to 129 output tokens ending at the anchor, and OLMo-2 yield still drops past 1,024 tokens with exact KV.

\begin{table*}[p]
\centering
\scriptsize
\renewcommand{\arraystretch}{0.94}
\setlength{\tabcolsep}{3.4200pt}
\begin{tabular}{llrrrrrrrr}
\toprule
 & & \multicolumn{4}{c}{Greedy ($T{=}0$)} & \multicolumn{4}{c}{Nucleus sampling ($T{=}1, p{=}0.7$)} \\
\cmidrule(lr){3-6} \cmidrule(l){7-10}
Model (Method) & Cap & Sp. ($\times$) & Tok/rd & Rd/s & Hit / Fus. (\%) & Sp. ($\times$) & Tok/rd & Rd/s & Hit / Fus. (\%) \\
\midrule
Ouro-2.6B (LoopMax) & 512 & 8.02 & 14.15 & 43.6 & -- / -- & 6.40$\pm$0.11 & 11.53 & 42.7 & -- / -- \\
 & 1,024 & 8.17 & 14.50 & 43.2 & -- / -- & 6.57$\pm$0.17 & 12.18 & 41.7 & -- / -- \\
 & 2,048 & 8.42 & 15.44 & 42.2 & -- / -- & 6.82$\pm$0.31 & 13.20 & 40.7 & -- / -- \\
Ouro-2.6B (2-stg sep.) & 512 & 8.97 & 9.47 & 74.3 & 85.1 / -- & 7.76$\pm$0.06 & 8.92 & 67.9 & 84.6 / -- \\
 & 1,024 & 9.11 & 9.60 & 74.3 & 85.4 / -- & 8.01$\pm$0.14 & 9.25 & 68.3 & 85.2 / -- \\
 & 2,048 & 9.36 & 9.90 & 74.6 & 85.9 / -- & 8.38$\pm$0.26 & 9.77 & 68.9 & 86.1 / -- \\
\rowcolor{ldtint} Ouro-2.6B (LoopDive) & 512 & 9.27 & 9.42 & 76.3 & 84.8 / 71.0 & 8.00$\pm$0.07 & 8.87 & 69.9 & 84.8 / 69.5 \\
\rowcolor{ldtint}  & 1,024 & 9.44 & 9.58 & 76.4 & 85.1 / 71.6 & 8.14$\pm$0.27 & 9.03 & 70.3 & 85.2 / 70.6 \\
\rowcolor{ldtint}  & 2,048 & 9.70 & 9.88 & 77.0 & 85.6 / 73.0 & 8.35$\pm$0.37 & 9.34 & 70.7 & 85.8 / 72.3 \\
\midrule
R-Llama (4-stg fold.) & 512 & 7.93 & 7.53 & 86.8 & 95.8 / -- & 4.88$\pm$0.15 & 6.02 & 65.1 & 95.6 / -- \\
 & 1,024 & 10.08 & 10.03 & 88.6 & 96.6 / -- & 5.72$\pm$0.14 & 7.41 & 66.7 & 95.5 / -- \\
 & 2,048 & 10.60 & 10.69 & 91.9 & 97.1 / -- & 6.79$\pm$0.75 & 9.01 & 69.2 & 96.5 / -- \\
\rowcolor{ldtint} R-Llama (LoopDive) & 512 & 8.45 & 7.19 & 96.4 & 97.2 / 69.5 & 4.93$\pm$0.34 & 5.88 & 66.3 & 97.4 / 75.1 \\
\rowcolor{ldtint}  & 1,024 & 10.83 & 9.20 & 102.3 & 98.3 / 77.4 & 5.42$\pm$0.18 & 6.61 & 68.6 & 97.4 / 78.1 \\
\rowcolor{ldtint}  & 2,048 & 14.36 & 10.93 & 104.4 & 98.6 / 81.6 & 6.41$\pm$1.07 & 8.69 & 70.4 & 98.0 / 81.0 \\
\midrule
Huginn-3.5B (4-stg fold.) & 512 & 8.96 & 8.26 & 30.3 & 65.5 / -- & 6.58$\pm$0.17 & 6.59 & 28.0 & 65.4 / -- \\
 & 1,024 & 10.72 & 9.46 & 32.4 & 70.7 / -- & 7.37$\pm$0.00 & 7.25 & 28.8 & 68.2 / -- \\
 & 2,048 & 13.94 & 11.01 & 36.2 & 78.1 / -- & 8.64$\pm$0.03 & 8.12 & 30.5 & 71.5 / -- \\
\rowcolor{ldtint} Huginn-3.5B (LoopDive) & 512 & 10.55 & 8.16 & 36.5 & 82.9 / 25.3 & 7.78$\pm$0.04 & 6.70 & 33.6 & 83.2 / 24.5 \\
\rowcolor{ldtint}  & 1,024 & 12.58 & 9.33 & 38.9 & 86.1 / 35.1 & 8.48$\pm$0.64 & 7.31 & 34.2 & 83.8 / 27.5 \\
\rowcolor{ldtint}  & 2,048 & 15.42 & 10.70 & 41.4 & 89.8 / 47.1 & 9.74$\pm$1.44 & 8.28 & 34.8 & 85.0 / 32.0 \\
\midrule
OLMo-2 (4-stg fold.) & 512 & 9.36 & 7.33 & 87.9 & 97.9 / -- & 6.14$\pm$0.25 & 6.23 & 67.8 & 96.9 / -- \\
 & 1,024 & 9.31 & 6.75 & 89.5 & 98.2 / -- & 6.07$\pm$0.11 & 6.26 & 69.0 & 96.7 / -- \\
 & 2,048 & 7.07 & 4.66 & 89.8 & 97.5 / -- & 4.68$\pm$0.67 & 4.32 & 69.5 & 96.5 / -- \\
\rowcolor{ldtint} OLMo-2 (LoopDive) & 512 & 9.92 & 7.23 & 93.6 & 97.8 / 72.6 & 5.78$\pm$0.58 & 5.84 & 68.5 & 97.5 / 75.1 \\
\rowcolor{ldtint}  & 1,024 & 10.14 & 6.69 & 98.3 & 97.9 / 82.3 & 6.13$\pm$0.50 & 6.11 & 70.2 & 98.0 / 80.2 \\
\rowcolor{ldtint}  & 2,048 & 5.73 & 3.49 & 101.0 & 99.3 / 93.7 & 4.42$\pm$0.21 & 3.56 & 73.1 & 98.4 / 90.0 \\
\bottomrule
\end{tabular}
\caption{Long-horizon scaling on the same 48 prompts per model (GSM8K, MATH500, HumanEval $\times 16$) sharing fixed AR caches at each output limit. Within each run before seed averaging, $(\text{Tok/rd})\cdot(\text{Rd/s})=\text{Tok/s}$.}
\label{tab:app_caps}
\bigskip
\scriptsize
\setlength{\tabcolsep}{3.65pt}
\begin{tabular}{@{}llrrrrrrr@{}}
\toprule
Model (Probe) & Bucket & Probes & $\bar Y_{\text{exact}}$ & $\bar Y_{\text{prov}}$ & $\Delta Y$ (Ex$-$Pr) & $P(Y_{\text{exact}}{\le}3)$ (\%) & Slot-0 $H$ & 12g Rep. (\%) \\
\midrule
OLMo-2 (Greedy) & 0--256 & 69 & 10.09 & 9.87 & $+$0.22 & 15.9 & 0.38 & 5.1 \\
 & 256--512 & 14 & 16.64 & 16.79 & $-$0.14 & 7.1 & 0.02 & 48.1 \\
 & 512--1024 & 13 & 17.08 & 17.62 & $-$0.54 & 7.7 & 0.07 & 76.1 \\
 & 1024--1536 & 12 & 10.83 & 10.83 & 0.00 & 33.3 & 0.40 & 92.0 \\
 & 1536--2048 & 12 & 5.83 & 5.83 & 0.00 & 75.0 & 0.69 & 89.4 \\
\midrule
OLMo-2 ($p{=}0.7$) & 0--256 & 73 & 7.95 & 7.73 & $+$0.22 & 29.7 & 0.50 & 4.9 \\
 & 256--512 & 23 & 14.03 & 13.85 & $+$0.18 & 14.8 & 0.32 & 27.5 \\
 & 512--1024 & 18 & 13.67 & 13.47 & $+$0.20 & 20.8 & 0.08 & 50.3 \\
 & 1024--1536 & 17 & 9.25 & 9.26 & $-$0.01 & 41.2 & 0.38 & 72.5 \\
 & 1536--2048 & 16 & 1.49 & 1.49 & 0.00 & 95.3 & 1.14 & 59.5 \\
\midrule
R-Llama (Greedy) & 0--256 & 61 & 9.82 & 9.85 & $-$0.03 & 23.0 & 0.39 & 4.8 \\
 & 256--512 & 12 & 14.75 & 14.25 & $+$0.50 & 0.0 & 0.04 & 36.6 \\
 & 512--1024 & 10 & 15.30 & 15.30 & 0.00 & 0.0 & 0.02 & 46.4 \\
 & 1024--1536 & 10 & 17.20 & 18.20 & $-$1.00 & 10.0 & 0.02 & 46.4 \\
 & 1536--2048 & 10 & 18.10 & 18.30 & $-$0.20 & 0.0 & 0.02 & 46.4 \\
\midrule
Huginn-3.5B (Greedy) & 0--256 & 72 & 9.58 & 8.18 & $+$1.40 & 16.7 & 0.53 & 6.5 \\
 & 256--512 & 17 & 14.59 & 13.18 & $+$1.41 & 5.9 & 0.05 & 48.7 \\
 & 512--1024 & 14 & 15.64 & 15.14 & $+$0.50 & 0.0 & 0.01 & 62.5 \\
 & 1024--1536 & 14 & 16.00 & 13.07 & $+$2.93 & 0.0 & 0.00 & 61.9 \\
 & 1536--2048 & 14 & 16.00 & 13.21 & $+$2.79 & 0.0 & 0.00 & 60.5 \\
\bottomrule
\end{tabular}
\caption{Per-block yield $Y{=}j{+}1$ at fixed offsets on AR trajectories, comparing exact and provisional draft KV at the same anchor with untruncated slot-0 target entropy $H$ in nats. Sampling averages Rao--Blackwellized expectations over four drafts per anchor on one trajectory per prompt. OLMo-2 yield drops past 1,024 tokens with either KV source ($|\text{mean }\Delta Y|{\le}0.01$ in the last two buckets, 6--9 surviving prompts).}
\label{tab:app_autopsy}
\end{table*}

\begin{table*}[p]
\centering
\footnotesize
\renewcommand{\arraystretch}{0.94}
\setlength{\tabcolsep}{4.1400pt}
\begin{tabular}{lllrrrrrrr}
\toprule
Model & $p$ & Method & Sp. ($\times$) & Tok/s & Tok/rd & Rd/s & Hit (\%) & Fus. (\%) & 3-Way (\%) \\
\midrule
Ouro-2.6B & 0.7 & Independent & 5.66$\pm$0.15 & 414.5 & 7.06 & 58.7 & 64.4 & 50.8 & -- \\
 &  & Tokenwise & 6.26$\pm$0.04 & 459.5 & 6.99 & 65.7 & 79.6 & 59.7 & -- \\
 &  & Gumbel (auto) & 5.33$\pm$0.08 & 383.3 & 6.95 & 55.2 & 78.4 & 59.7 & -- \\
 &  & Gumbel (matched) & 5.76$\pm$0.08 & 416.3 & 6.94 & 60.0 & 78.5 & 57.3 & -- \\
 &  & Gumbel (margin) & 5.34$\pm$0.09 & 385.0 & 6.97 & 55.2 & 78.4 & 59.9 & -- \\
\rowcolor{ldtint}  &  & Joint (LoopDive) & \textbf{6.27}$\pm$0.17 & 460.8 & 6.98 & 66.0 & 80.5 & 60.6 & -- \\
\midrule
Ouro-2.6B & 0.9 & Independent & 4.65$\pm$0.09 & 354.7 & 6.50 & 54.5 & 55.4 & 45.2 & -- \\
 &  & Tokenwise & 5.45$\pm$0.10 & 407.5 & 6.37 & 64.0 & 77.5 & 58.7 & -- \\
 &  & Gumbel (auto) & 4.50$\pm$0.05 & 334.6 & 6.29 & 53.2 & 76.8 & 58.2 & -- \\
 &  & Gumbel (matched) & 4.84$\pm$0.05 & 359.8 & 6.28 & 57.3 & 76.9 & 56.2 & -- \\
 &  & Gumbel (margin) & 4.54$\pm$0.05 & 337.2 & 6.30 & 53.5 & 76.9 & 59.6 & -- \\
\rowcolor{ldtint}  &  & Joint (LoopDive) & \textbf{5.46}$\pm$0.09 & 414.5 & 6.39 & 64.9 & 79.7 & 59.8 & -- \\
\midrule
R-Llama & 0.7 & Independent & 2.89$\pm$0.17 & 227.9 & 6.00 & 38.0 & 62.3 & 16.5 & 64.0 \\
 &  & Tokenwise & 5.13$\pm$0.04 & 410.4 & 6.15 & 66.8 & 97.4 & 73.3 & 92.4 \\
 &  & Joint (refresh) & 5.01$\pm$0.06 & 394.3 & 6.01 & 65.6 & 97.5 & 73.3 & 92.6 \\
 &  & Shared Gumbel & \textbf{5.68}$\pm$0.26 & 448.8 & 5.78 & 77.6 & 97.2 & 72.5 & 92.2 \\
\rowcolor{ldtint}  &  & Joint (LoopDive) & 5.06$\pm$0.05 & 399.3 & 6.06 & 65.8 & 97.4 & 74.1 & 93.0 \\
\midrule
R-Llama & 0.9 & Independent & 1.78$\pm$0.09 & 137.3 & 4.55 & 30.2 & 46.0 & 6.4 & 51.9 \\
 &  & Tokenwise & 3.64$\pm$0.08 & 281.2 & 4.49 & 62.7 & 97.2 & 76.1 & 92.0 \\
 &  & Joint (refresh) & 3.59$\pm$0.13 & 276.9 & 4.41 & 62.8 & 97.6 & 77.9 & 92.8 \\
 &  & Shared Gumbel & \textbf{4.26}$\pm$0.15 & 328.7 & 4.42 & 74.4 & 97.4 & 77.1 & 92.4 \\
\rowcolor{ldtint}  &  & Joint (LoopDive) & 3.65$\pm$0.08 & 282.4 & 4.53 & 62.4 & 97.4 & 77.8 & 93.5 \\
\midrule
Huginn-3.5B & 0.7 & Independent & 5.85$\pm$0.18 & 169.4 & 6.81 & 24.9 & 61.0 & 9.7 & 42.1 \\
 &  & Tokenwise & 7.34$\pm$0.15 & 217.1 & 6.72 & 32.3 & 80.5 & 19.7 & 46.9 \\
 &  & Joint (refresh) & 7.66$\pm$0.16 & 225.3 & 6.88 & 32.8 & 83.4 & 23.3 & 50.0 \\
 &  & Shared Gumbel & 7.33$\pm$0.08 & 213.9 & 6.63 & 32.3 & 81.7 & 20.3 & 46.3 \\
\rowcolor{ldtint}  &  & Joint (LoopDive) & \textbf{7.67}$\pm$0.14 & 228.2 & 6.94 & 32.9 & 83.4 & 23.8 & 50.9 \\
\midrule
Huginn-3.5B & 0.9 & Independent & 4.07$\pm$0.13 & 118.5 & 5.58 & 21.2 & 48.1 & 4.6 & 34.5 \\
 &  & Tokenwise & 5.91$\pm$0.10 & 169.6 & 5.25 & 32.3 & 81.4 & 21.9 & 47.4 \\
 &  & Joint (refresh) & \textbf{6.27}$\pm$0.12 & 178.0 & 5.38 & 33.1 & 84.8 & 25.6 & 50.3 \\
 &  & Shared Gumbel & 5.51$\pm$0.05 & 158.3 & 5.06 & 31.3 & 81.5 & 21.8 & 46.8 \\
\rowcolor{ldtint}  &  & Joint (LoopDive) & 6.22$\pm$0.17 & 175.4 & 5.30 & 33.1 & 84.5 & 27.4 & 53.1 \\
\midrule
OLMo-2 & 0.7 & Independent & 3.22$\pm$0.08 & 218.2 & 5.61 & 38.9 & 63.6 & 21.1 & 70.4 \\
 &  & Tokenwise & 5.78$\pm$0.31 & 389.8 & 5.69 & 68.5 & 97.4 & 75.6 & 93.5 \\
 &  & Joint (refresh) & 5.88$\pm$0.12 & 396.3 & 5.79 & 68.4 & 97.6 & 75.5 & 93.5 \\
 &  & Shared Gumbel & \textbf{6.14}$\pm$0.26 & 422.5 & 5.59 & 75.6 & 97.5 & 75.7 & 93.4 \\
\rowcolor{ldtint}  &  & Joint (LoopDive) & 5.82$\pm$0.21 & 392.6 & 5.71 & 68.8 & 97.6 & 76.8 & 94.0 \\
\midrule
OLMo-2 & 0.9 & Independent & 1.98$\pm$0.14 & 135.9 & 4.41 & 30.8 & 46.5 & 6.9 & 52.2 \\
 &  & Tokenwise & 4.26$\pm$0.12 & 289.0 & 4.44 & 65.2 & 97.1 & 76.6 & 92.7 \\
 &  & Joint (refresh) & 4.10$\pm$0.17 & 281.2 & 4.28 & 65.8 & 97.7 & 78.4 & 93.0 \\
 &  & Shared Gumbel & \textbf{4.37}$\pm$0.15 & 298.2 & 4.16 & 71.6 & 97.2 & 77.2 & 92.5 \\
\rowcolor{ldtint}  &  & Joint (LoopDive) & 4.21$\pm$0.16 & 287.5 & 4.40 & 65.4 & 97.5 & 78.0 & 93.5 \\
\bottomrule
\end{tabular}
\caption{Online coupling with shared AR caches and a 512-token cap. Speedups show means and standard deviations over three seeds. On Ouro-2.6B, LoopDive improves on the three Shared Gumbel rankers by \mbox{8.8--21.1\%} using unrounded means. Height retention gives the highest three-way agreement on each deep model. Among LoopDive blocks reaching all three checks, $4{\to}8$ agreement is 94.3--95.2\% on R-Llama and OLMo-2 and 56.7--58.8\% on Huginn.}
\label{tab:app_samplers}
\end{table*}

\begin{table*}[!t]
\centering
\footnotesize
\renewcommand{\arraystretch}{0.95}
\setlength{\tabcolsep}{4.8pt}
\begin{tabular}{@{}llrrrrrrrr@{}}
\toprule
 & & \multicolumn{2}{c}{Forward pass} & \multicolumn{4}{c}{LoopDive components} & \multicolumn{2}{c}{Est. sum} \\
\cmidrule(lr){3-4}\cmidrule(lr){5-8}\cmidrule(l){9-10}
Model & $P$ & Sep. & LD (change) & Logits$\to p$ & Verify rem. & Draft samp. & KV & Sep. & LD \\
\midrule
Ouro-2.6B & 256 & 10.78 & 8.83 ($-$18.1\%) & 0.73 & 0.49 & 0.47 & 0.22 & 12.66 & 10.87 \\
 & 1024 & 11.20 & 9.55 ($-$14.7\%) & 0.48 & 0.51 & 0.09 & 0.23 & 12.48 & 10.98 \\
 & 2048 & 11.74 & 10.30 ($-$12.3\%) & 0.46 & 0.52 & 0.09 & 0.22 & 13.00 & 11.71 \\
\midrule
R-Llama & 256 & 8.23 & 7.03 ($-$14.6\%) & 3.52 & 0.81 & 1.04 & 0.65 & 12.51 & 13.04 \\
 & 1024 & 8.50 & 7.36 ($-$13.4\%) & 2.01 & 0.80 & 1.41 & 0.65 & 12.34 & 12.23 \\
 & 2048 & 8.71 & 7.69 ($-$11.8\%) & 3.16 & 0.80 & 1.38 & 0.65 & 13.73 & 13.66 \\
\midrule
Huginn-3.5B & 256 & 14.52 & 13.21 ($-$9.0\%) & 1.72 & 0.65 & 0.67 & 2.29 & 17.99 & 18.54 \\
 & 1024 & 15.78 & 14.44 ($-$8.5\%) & 0.97 & 0.63 & 0.68 & 2.28 & 18.66 & 19.00 \\
 & 2048 & 17.61 & 16.20 ($-$8.0\%) & 0.60 & 0.70 & 0.12 & 2.27 & 19.92 & 19.87 \\
\midrule
OLMo-2 & 256 & 8.77 & 7.54 ($-$14.1\%) & 2.79 & 0.76 & 1.16 & 0.63 & 12.68 & 12.89 \\
 & 1024 & 9.32 & 8.13 ($-$12.7\%) & 1.57 & 0.75 & 0.79 & 0.64 & 11.90 & 11.87 \\
 & 2048 & 10.02 & 8.82 ($-$12.1\%) & 2.55 & 0.75 & 0.79 & 0.62 & 13.22 & 13.53 \\
\bottomrule
\end{tabular}
\caption{Component times in ms on isolated hit steps ($T{=}1$, $p{=}0.7$) with two stages on Ouro and four plus a scout on deep models, including output projections. Verification remainder excludes probability conversion, and LoopDive (LD) adds the Ouro depth-1 ranker. Separate drafting (Sep.) uses its own KV timings, while both sums share final-check and draft-sampling times and exclude scheduling and refill.}
\label{tab:app_latency}

\bigskip
\footnotesize
\renewcommand{\arraystretch}{0.96}
\setlength{\tabcolsep}{7.8pt}
\begin{tabular}{@{}lrrrrrrr@{}}
\toprule
 & & \multicolumn{3}{c}{Peak allocated (MiB)} & \multicolumn{3}{c}{Peak reserved (MiB)} \\
\cmidrule(lr){3-5} \cmidrule(l){6-8}
Model ($M$) & Drafter & AR & LoopMax & LoopDive & AR & LoopMax & LoopDive \\
\midrule
Ouro-2.6B (2048) & 805.3M & 8855 & 10690 & 10482 & 9420 & 11670 & 11346 \\
Ouro-1.4B (2048) & 402.7M & 4667 & 5710 & 5515 & 4944 & 6176 & 5922 \\
R-Llama (2048) & 155.2M & 3706 & 5688 & 4267 & 4442 & 6314 & 4536 \\
Huginn-3.5B (4096) & 892.2M & 19119 & 21202 & 21202 & 19666 & 22086 & 21812 \\
OLMo-2 (2048) & 243.3M & 6524 & 8426 & 7437 & 6962 & 8720 & 7566 \\
\bottomrule
\end{tabular}
\caption{Peak GPU memory during warm 256-token decoding (including prefill and method scratch) in separate processes. $M$ is cache capacity in tokens, drafter counts exclude shared parameters, and LoopDive reduces peak allocation by 1.39\,GiB relative to LoopMax on R-Llama.}
\label{tab:app_vram}

\end{table*}

\newpage
\paragraph{Online coupling and draft reuse.}
Tables~\ref{tab:ablations} and~\ref{tab:app_samplers} use up to 32 prompts per task (MBPP \texttt{full} test split and round-robin BBH subtasks) with shared AR caches and a 512-token cap. Ouro-2.6B adds AIME and the first 32 Spec-Bench first-turn prompts \citep{specbench}, and evaluates three Shared Gumbel rankers (auto, matched, margin).

Hit averages final agreement on continuing steps equally across tasks per seed. Fus.\ measures midpoint reuse among verified blocks. Among blocks checked three times, 3-Way measures uninterrupted agreement. Retaining the height improves this rate over refreshing it in all 18 paired deep-model runs. Section~\ref{sec:ablations} reports redrafts per release round.

\newpage
\begin{table}[!t]
\centering
\footnotesize
\renewcommand{\arraystretch}{0.96}
\setlength{\tabcolsep}{5.7pt}
\begin{tabular}{@{}lrrrr@{}}
\toprule
Model ($P{=}512$) & $B_{\text{req}}{=}1$ & $2$ & $4$ & $8$ \\
\midrule
Ouro-2.6B & 83.8 & 154.0 & 297.5 & 562.1 \\
R-Llama & 77.4 & 150.8 & 299.0 & 576.9 \\
Huginn-3.5B & 29.9 & 58.7 & 111.8 & 202.6 \\
OLMo-2 & 68.5 & 129.5 & 252.9 & 480.4 \\
\bottomrule
\end{tabular}
\caption{Batched AR step throughput (tok/s) at fixed position $P{=}512$, excluding prefill, sampling, and stop checks.}
\label{tab:app_ar_batch}
\end{table}

\paragraph{Runtime and memory.}
Table~\ref{tab:app_latency} measures component times on isolated hit steps at matched stage counts, while end-to-end timings include refills and redrafting. Tables~\ref{tab:app_vram} and~\ref{tab:app_ar_batch} report peak memory and batched AR step throughput.

\paragraph{Cache capacity.}
In a separate MT-Bench check on both Ouro models and Huginn, the conservative guard switched to AR once, for the final 62 tokens of a greedy Huginn second turn, and never triggered under sampling.

\begin{table*}[!t]
\centering
\footnotesize
\renewcommand{\arraystretch}{0.96}
\setlength{\tabcolsep}{4.1pt}
\begin{tabular*}{\textwidth}{@{\extracolsep{\fill}}llrrrrrr@{}}
\toprule
 & & \multicolumn{4}{c}{Answer accuracy (\%)} & \multicolumn{2}{c}{Python parse rate (\%)} \\
\cmidrule(lr){3-6}\cmidrule(l){7-8}
Model & Mode & GSM8K & MATH500 & AIME25 & BBH & HumanEval & MBPP \\
\midrule
Ouro-2.6B & Greedy & 88.3 / 89.8 & 59.4 / 60.9 & 13.3 / 13.3 & 73.4 / 72.7 & 100.0 / 100.0 & 98.4 / 99.2 \\
 & $p{=}0.7$ & 86.2 / 87.0 & 51.3 / 52.9 & 3.3 / 5.6 & 77.9 / 78.6 & 99.6 / 99.4 & 98.7 / 99.2 \\
Ouro-1.4B & Greedy & 87.5 / 90.6 & 58.6 / 58.6 & 6.7 / 6.7 & 69.5 / 71.1 & 100.0 / 100.0 & 100.0 / 100.0 \\
 & $p{=}0.7$ & 86.2 / 85.9 & 56.0 / 53.6 & 5.6 / 7.8 & 67.7 / 64.6 & 100.0 / 100.0 & 99.2 / 99.0 \\
R-Llama & Greedy & 57.8 / 59.4 & 22.7 / 25.8 & -- & 28.1 / 28.1 & 82.9 / 82.9 & 93.8 / 94.5 \\
 & $p{=}0.7$ & 49.5 / 49.7 & 21.6 / 20.8 & -- & 31.5 / 30.7 & 81.3 / 82.5 & 85.2 / 87.5 \\
Huginn-3.5B & Greedy & 28.1 / 28.1 & 13.3 / 12.5 & 0.0 / 0.0 & 35.9 / 36.7 & 98.8 / 98.8 & 94.5 / 95.3 \\
 & $p{=}0.7$ & 24.5 / 17.4 & 7.0 / 6.5 & 0.0 / 1.1 & 32.0 / 32.0 & 98.6 / 97.8 & 79.7 / 79.7 \\
\bottomrule
\end{tabular*}
\caption{BF16 results as AR / LoopDive. Sampling averages three seeds at $p{=}0.7$. We applied \texttt{ast.parse} to separate generations on HumanEval (164 prompts) and MBPP (128) without executing the code.}
\label{tab:app_acc}
\end{table*}

\newpage
\section{Decoding Fidelity}
\label{app:checks}

\paragraph{FP32 agreement.}
In IEEE FP32 with TF32 disabled, LoopDive matches AR token for token in all 20 greedy runs across the five models (up to 256 tokens per prompt).

Under nucleus sampling ($p{=}0.9$), prefix-conditional $\chi^2$ checks against a CPU FP64 reference in steady state and under frequent refills produce zero out-of-nucleus draws with a minimum $p$-value of 0.075.

\newpage
\paragraph{BF16 task accuracy.}
Table~\ref{tab:app_acc} compares BF16 downstream accuracy under greedy decoding and sampling at $p{=}0.7$ alongside static Python parse rates. Pairing LoopDive with AR by model, task, and mode (averaging over seeds under sampling), the median absolute accuracy gap across the 30 math and reasoning entries is 0.8 percentage points.

\end{document}